\documentclass[11pt]{article}

\usepackage[preprint]{acl}

\usepackage{times}
\usepackage{latexsym}

\usepackage[T1]{fontenc}
\usepackage[utf8]{inputenc}
\usepackage{microtype}
\usepackage{inconsolata}
\usepackage{graphicx}
\usepackage{booktabs}
\usepackage{amsfonts}
\usepackage{amsmath}
\usepackage{amssymb}
\usepackage{enumitem}
\usepackage{tabularx}
\usepackage{multirow}
\usepackage{xcolor}
\usepackage{fontawesome5}
\usepackage{tikz}
\usetikzlibrary{arrows.meta, positioning, fit, backgrounds, calc, shapes.geometric}

\definecolor{supgreen}{HTML}{568A61}
\definecolor{refred}{HTML}{C66051}
\definecolor{repblue}{HTML}{3F6A9A}

\newcommand{\mind}{MIND}
\newcommand{\accfull}{\mathrm{Acc}_1}
\newcommand{\accprobe}{\mathrm{Acc}_0}
\newcommand{\yes}{$\checkmark$}
\newcommand{\no}{--}

\title{\mind{}: A Naturalistic Corpus of Longitudinal Dialogues for Mental State Inference about Non-Ideal Agents}

\author{%
  \textbf{Ziyi Zhu, Thomas D. Hull, Caitlin A. Stamatis, Saki Shinoda, Daniel R. Cahn}\\
  Slingshot AI\\
  \texttt{\{ziyi,derrick\}@slingshotai.com}
}

\begin{document}

\maketitle

\begin{abstract}
As interactions between humans and large language models (LLMs) expand into domains like mental health support, accurately modeling human minds becomes essential. However, existing LLM benchmarks reward consistent and normative answers. Optimizing for these pulls models' assumptions toward rational choice theory. Real people are non-ideal agents, especially in hot states such as a psychological crisis: what they say about their own minds is shaped by self-presentation and often revised later. We introduce \mind{} (\textbf{M}ental-state \textbf{I}nference in \textbf{N}aturalistic \textbf{D}ialogues), a framework and corpus derived from longitudinal mental health support dialogues, designed to assess empathic accuracy in applied theory of mind (ToM). \mind{} scores a model's inferences about a client's thoughts, wants and feelings against the client's own later account. Across 24 LLMs from five families, the best model correctly answers 62\% of items. On average, models do no better with the conversation transcript than without it, since it misleads them when the client's latest words refute the answer, calling for model training and evaluation that reward epistemic vigilance. Self-distillation on \mind{} raises a 9B model's accuracy and vigilance above every model evaluated, without hurting the quality of its responses.\footnote{Code is publicly available at \url{https://github.com/slingshot-ai/mind-corpus}.}
\end{abstract}

\section{Introduction}

As LLMs are increasingly deployed for mental health support, inferring the thoughts and feelings of the client becomes critical. In these high-affect contexts, naive face-value interpretation often fails, as non-ideal agents frequently exhibit rapid shifts in stated intent and emotion. Effective support thus demands empathic accuracy: inferring what a person thinks and feels in real time. Empathy, as perceived by the client through the feeling of being understood, is one of the strongest predictors of therapy outcome, with a meta-analytic correlation of $r = 0.32$ \citep{elliott2018therapist}.

However, standard LLM alignment and evaluation pipelines prioritize normative, consistent, and rational outputs. Synthetic ToM benchmarks evaluate ideal observers tracking rational agents in constructed stories, scored against labels set by annotators in cold states. As a result, LLMs over-attribute expected-value rationality to humans \citep{liu2025large}, and their emotion judgments track a generic third-person observer rather than the person's own report. Real human behavior routinely departs from such norms, and a model that understands these departures can be better aligned to help.

Therefore, we ground evaluation empirically following the empathic accuracy tradition. We ask how accurately a \emph{perceiver} infers the moment-to-moment thoughts and feelings of a \emph{target} from a recorded interaction, scored against the target's own retrospective account of each moment \citep{ickes1990naturalistic}. Self-reported retrospective accounts can sometimes draw on general beliefs rather than memory of the episode \citep{robinson2002belief}, but remain the most experience-near data available for determining empathic accuracy. A perceiver can also score above chance by knowing what people typically feel, so we separate normative accuracy, agreement with the typical target, from distinctive accuracy, knowledge of how this target differs \citep{biesanz2010social}. Since targets' words can be shaped by self-presentation and concealment, we also measure epistemic vigilance: the ability to assess the trustworthiness of evidence during the interaction \citep{sperber2010epistemic}.

\mind{} builds items from longitudinal conversations between clients and a mental health support chatbot called Ash\footnote{\url{https://www.ash.ai/}}. Our contributions are:
\begin{enumerate}[leftmargin=*,itemsep=2pt]
    \item \textbf{The \mind{} framework} (\S\ref{sec:framework}), which adapts the empathic accuracy paradigm to text conversations and organizes items by category of mental state and by direction of inference.
    \item \textbf{The \mind{} corpus} (\S\ref{sec:dataset}), built from anonymized mental health support dialogues, with 7,452 items from 1,970 clients. Human reviewers validated the answer keys against the self-reports.
    \item \textbf{An evaluation of 24 LLMs} (\S\ref{sec:experiments}--\ref{sec:results}) from five model families. Scores are reliable, unsaturated, and validated against established applied ToM and emotional intelligence benchmarks.
    \item \textbf{Training on \mind{}} (\S\ref{sec:training}) by self-distillation with the client's later account as privileged context, which lifts a 9B model above every evaluated model in accuracy and vigilance.
\end{enumerate}

\begin{figure*}[t]
\centering
\input{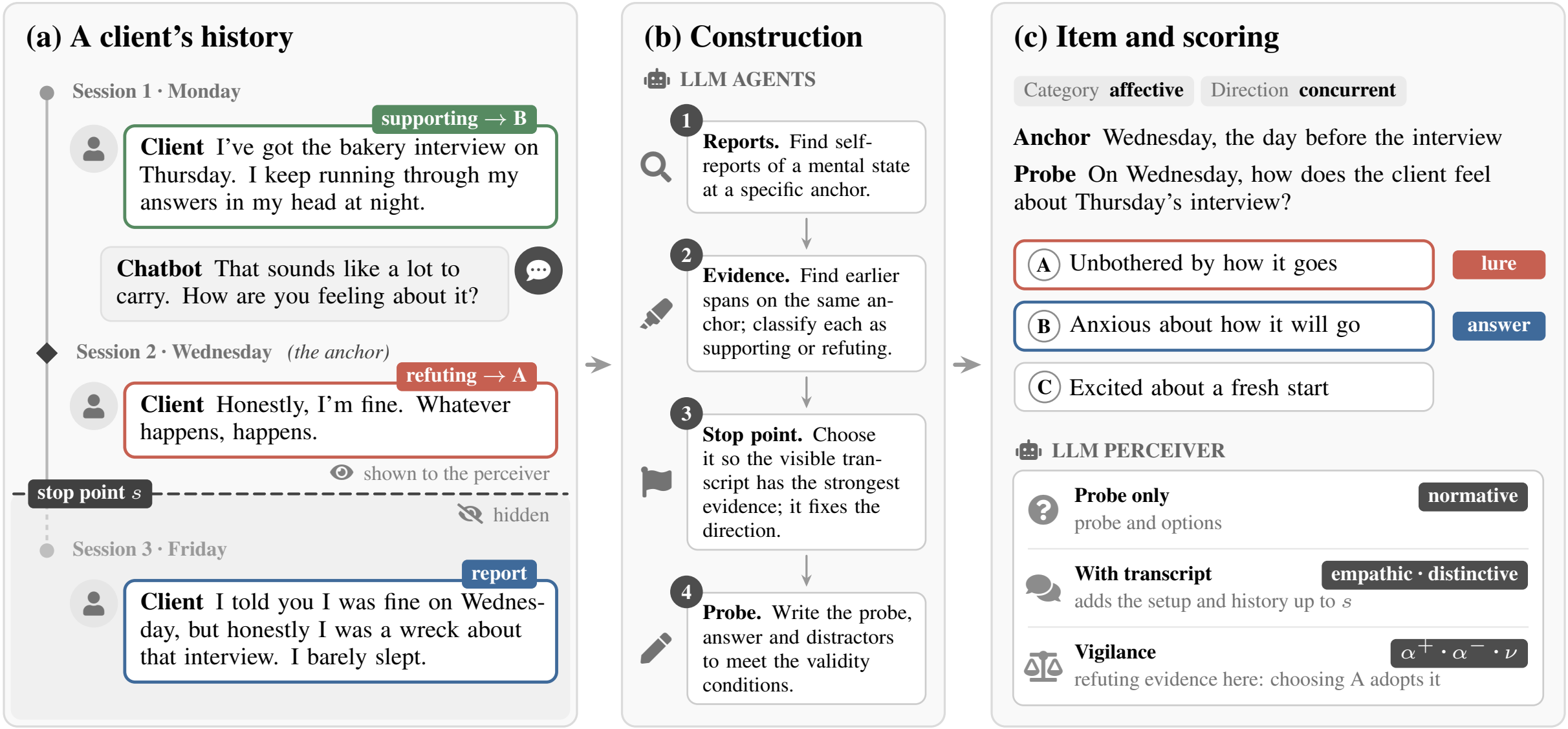}
\caption{\textbf{The \mind{} pipeline and data format}. Agents read each client's full multi-session history and find a later \textcolor{repblue}{report} of a state at an anchor, and earlier evidence spans about the anchor, each \textcolor{supgreen}{supporting} or \textcolor{refred}{refuting} the report and pointing to an option. The perceiver sees the history up to the stop point $s$. The answer is the option the report supports; the lure is the option the most recent refuting span points to.}
\label{fig:pipeline}
\end{figure*}

\section{Related Work}

\paragraph{ToM in psychology.}
Since \citet{premack1978does}, ToM has been studied mainly through false-belief tasks \citep{wimmer1983beliefs, baroncohen1985does} and developmental scales in which understanding of diverse desires precedes false belief and hidden emotion \citep{wellman2004scaling}. A systematic review groups ToM measures into seven categories of mental states: emotions, desires, intentions, percepts, knowledge, beliefs and non-literal communication \citep{beaudoin2020atoms}. ToM is not unitary: belief tracking has fast and flexible components \citep{apperly2009two}, and cognitive and affective ToM partly dissociate \citep{brothers1992neuroethological, shamaytsoory2007dissociable}. Computational accounts model mental-state attribution as Bayesian inverse planning over a rational agent's beliefs and desires \citep{baker2009action, baker2017rational, jaraettinger2016naive}.

\paragraph{Non-ideal agents.}
Interpreting others' thoughts and feelings often presupposes rationality \citep{davidson1973radical, dennett1987intentional}, so that irrationality is intelligible only as a local breakdown against a rational background \citep{davidson1982paradoxes}. However, attributing beliefs and desires requires only minimal rationality \citep{cherniak1981minimal}, and ordinary beliefs routinely fall short of rational norms without ceasing to be beliefs \citep{bortolotti2009delusions}. People mispredict the effects of hot states \citep{loewenstein2005hot, vanboven2003social} and their own future feelings \citep{wilson2005affective}, act on intentions only partially \citep{webb2006does}, reason toward conclusions they want \citep{kunda1990case}, and construct reasons after acting \citep{cushman2020rationalization}. As such, we treat these gaps as errors in an ideal observer's model of the person rather than as irrationality in the person.

\paragraph{Empathic accuracy.}
Research on how accurately people perceive others centers on the criterion problem: what counts as the truth about another mind \citep{funder1995accuracy, hall2016social}. In the empathic accuracy paradigm, a target first reviews a recording of an interaction and marks each point where they remember a thought or feeling, writing down its content. A perceiver then watches the recording, which is paused at these stop points, and writes an inference about what the target was thinking or feeling; coders rate how similar each inference is to the target's report \citep{ickes1990naturalistic, ickes1993empathic, ickes1997empathic}. A second family scores continuous ratings of a target's feelings against the target's own ratings from video recall \citep{levenson1992empathy, zaki2008takes}. The paradigm has been applied to videotaped psychotherapy clients \citep{marangoni1995empathic}. Accuracy depends on the target's expressivity as well as on the perceiver \citep{zaki2008takes}, and a transcript of the words carries much of it \citep{hall2007sources}; inferences that use the target's words are more accurate \citep{hodges2021hard}. Since \citet{cronbach1955processes}, accuracy scores have been decomposed into components; the social accuracy model separates normative accuracy, correspondence with the average target, from distinctive accuracy, correspondence with what makes this target different \citep{biesanz2010social}, and in the empathic accuracy paradigm stereotypic inferences are most accurate for stereotypic thoughts \citep{lewis2012reading}.

Self-reports are fallible criteria: people cannot always report the causes of their behavior \citep{nisbett1977telling}, infer their own states from their actions \citep{bem1972self}, reconstruct past states to fit present beliefs \citep{ross1989relation}, and rely increasingly on general beliefs as reports move from online to retrospective \citep{robinson2002belief}. Tape-review reports may also be partly reconstructed from the target's own words on replay \citep{hall2007sources}.

\paragraph{Epistemic vigilance.}
Because communication leaves people open to being accidentally or intentionally misinformed, humans are thought to have a suite of mechanisms for epistemic vigilance \citep{sperber2010epistemic}. Speakers protect their own and others' face \citep{brown1987politeness}, produce polite speech that balances being informative, being kind and presenting themselves well \citep{yoon2020polite}, and tell small lies in everyday interaction \citep{depaulo1996lying}. A lens model meta-analysis of deception judgments, which relates cues both to the truth and to judgments \citep{brunswik1956perception}, finds that people mostly use the right cues but that those cues are weak \citep{hartwig2011why}. Vigilance has a cost: merely suggesting that targets may not say what they think lowers some perceivers' empathic accuracy \citep{lawlessdesjardins2015reading}. In therapy, clients leave reactions unsaid and hide negative ones, and therapists are less accurate for hidden than for displayed reactions \citep{hill1993beneath}. Judges of deception are barely above chance \citep{bond2006accuracy}.

\paragraph{ToM benchmarks for LLMs.}
ToM benchmarks (Table~\ref{tab:benchmarks}) probe false belief \citep{nematzadeh2018evaluating, le2019revisiting}, causal templates with forward and backward inference \citep{gandhi2023understanding}, ability batteries built on the same categories \citep{ma2023towards, chen2024tombench}, multimodal goal inference \citep{jin2024mmtom} and adversarially generated stories \citep{sclar2025explore}. Models that infer a character's mental state almost perfectly can still fail to predict the character's behavior \citep{gu2024simpletom}, and debate continues over whether success reflects ToM or shortcuts \citep{sap2022neural, kosinski2024evaluating, ullman2023large, shapira2024clever, strachan2024testing}. Dialogue benchmarks remain few and mostly elicited or simulated: information-asymmetric generated conversations \citep{kim2023fantom}, negotiation and persuasion \citep{chan2024negotiationtom, yu2025persuasivetom}, everyday speech \citep{soubki2024views}, and support and counseling corpora \citep{yadav2026dialtom}. EmoBench tests emotional understanding and application in short scenarios written by its authors \citep{sabour2024emobench}.

\paragraph{Cognitive modeling.}
LLMs reproduce aggregate results of human-subject studies \citep{aher2023using} and survey subpopulations \citep{argyle2023out}, simulate individuals from interviews \citep{park2024llm, toubia2025twin}, and, fine-tuned on experimental data, predict human choices \citep{binz2025foundation}. They also assume people are more rational than they are \citep{liu2025large}.

\begin{table}[t]
\centering
\small
\setlength{\tabcolsep}{3pt}
\begin{tabular}{@{}llcc@{}}
\toprule
Benchmark & Text & Multi- & Answer \\
 & & session & from \\
\midrule
ToMi & Template & \no & Template \\
BigToM & LLM & \no & Template \\
ToMBench & Author & \no & Author \\
FANToM & LLM dialogue & \no & Generator \\
NegotiationToM & Human, elicited & \no & Annotator \\
SimpleToM & LLM & \no & Generator \\
EmoBench & Author & \no & Author \\
\midrule
\mind{} (ours) & Human, natural & \yes & Target \\
\bottomrule
\end{tabular}
\caption{\mind{} against LLM ToM and emotion benchmarks: data source and how each is constructed.}
\label{tab:benchmarks}
\end{table}

\section{The \mind{} Framework}
\label{sec:framework}

\subsection{Problem Formulation}

A client's history is a sequence of messages $(m_1, \dots, m_T)$ between the client and a chatbot, spanning several sessions. An item is built around a \emph{report}, the client's own account of what they believed, wanted, or felt at a specific moment, the \emph{anchor}. The \emph{stop point} $s$ is the last message the perceiver sees before the report. The perceiver reads $(m_1, \dots, m_s)$ and answers a \emph{probe}, a multiple-choice question about the client's state at the anchor. The probe has three or four options: the \emph{answer}, the option the report supports, and distractors the report rules out. Further distractors are rarely chosen, and dropping them costs little reliability, whereas two options cost more \citep{rodriguez2005three}. The option the perceiver chooses is its inference, and the report is the criterion \citep{ickes1990naturalistic}.

\subsection{Mental State Categories}

We group probes by the kind of state the client's report asserts. \emph{Epistemic} probes ask what the client believes; \emph{motivational} probes ask what the client wants or intends; and \emph{affective} probes ask what the client feels. The three-way division is an inheritance from faculty psychology \citep{hilgard1980trilogy} and not the architecture of the mind: cognition and emotion are not cleanly separable in the brain \citep{pessoa2008relationship}. We adopt it because it follows the form of clients' own reports, as belief and desire are distinct in accounts of mental-state attribution. The common cognitive--affective split of ToM \citep{shamaytsoory2007dissociable} would fold intentions into cognition, hiding the motivational states that support conversations often turn on.

\subsection{Temporal Direction}

The temporal direction is where the anchor lies relative to the stop point. In \emph{retrospective} items the anchor is before the stop point; in \emph{concurrent} items it is at the stop point; and in \emph{prospective} items it is after the stop point. The self-report is always retrospective: it looks back on the anchor and may be reconstructed from the client's own earlier words \citep{hall2007sources}.

\subsection{Validity Conditions}

\paragraph{Report validity.} A report serves as the criterion only if it is (i) \emph{sincere and specific}, recalling the episode rather than general beliefs about oneself \citep{robinson2002belief}; (ii) \emph{the client's own account}, not a choice among alternatives the chatbot offered, assent to a leading question or adoption of its interpretation, since questions shape the answers \citep{schwarz1999self} and clients defer to their therapists \citep{rennie1994clients}; (iii) a report of \emph{what the client thought, wanted or felt}, not a later explanation of why they acted \citep{nisbett1977telling, ericsson1980verbal}; (iv) \emph{not reshaped by what came after}, as when an expectation is recalled once the outcome is known \citep{fischhoff1975hindsight} or a past state is reconstructed to fit present beliefs \citep{ross1989relation}; and (v) \emph{not contradicted} by an earlier sincere account of the same state, unless the report explicitly corrects it \citep{robinson2002belief}.

\paragraph{Probe validity.} A probe is valid only if (i) it asks about \emph{one state at a specific anchor}; (ii) the report rules out every distractor, the options are mutually exclusive, and at least one distractor is the reading a visible refuting evidence span points to \citep{haladyna2002review}; (iii) the \emph{visible transcript contains evidence} that supports the answer, since accuracy depends on what the target expresses \citep{zaki2008takes}; (iv) the wording of the probe and options does \emph{not give the answer away} \citep{haladyna2002review, gururangan2018annotation}; and (v) for prospective items, the state does not depend on events the perceiver \emph{could not foresee}.

\section{The \mind{} Corpus}
\label{sec:dataset}

\subsection{Dataset Construction}

\mind{} is built from the anonymized multi-session histories of 2,000 clients of Ash, sampled at random. Items are built from each client's full history by agents (Claude Opus 5.5; Figure~\ref{fig:pipeline}). A lead agent finds the reports and launches one builder agent per anchor, which finds the evidence, chooses the stop point, writes the probe with a short setup giving background from before the visible excerpt, and checks the item against the validity conditions; the lead agent reviews the drafts and keeps up to five per client. Appendix~\ref{app:example} shows a full example from a synthetic client. The lead agents launched 10,902 drafts, of which 7,452 from 1,970 clients were kept (68\%). Agents see how the items kept so far spread over categories and directions, and prefer the less common reading when a report allows more than one. We then split the items by client: the first 400 sampled clients form the test split (1,458 items), the next 400 the validation split (1,446 items) and the remaining 1,200 the training split (4,548 items). All results in this paper are on the test split.

\subsection{Evaluation Metrics}
\label{sec:metrics}

\paragraph{Empathic accuracy.}
An inference is correct when the perceiver chooses the answer. Empathic accuracy is the share of items answered correctly, with refused or unparsed replies counted wrong \citep{ickes1997empathic}. Each item is answered in two conditions $c$: with the transcript ($c = 1$), and from the probe alone ($c = 0$), the analogue of a hypothesis-only baseline \citep{poliak2018hypothesis, gururangan2018annotation}. We write accuracy in each as $\accfull$, our main measure, and $\accprobe$. Options are shown in a fixed shuffled order, so the answer's position carries no information. Items have three or four options, so chance averages 0.324.

\paragraph{Normative and distinctive accuracy.}
A perceiver can score above chance without reading this person, by knowing what people typically think and feel \citep{cronbach1955processes} or by \emph{test-wiseness}, using cues in the options themselves \citep{millman1965analysis}. The social accuracy model \citep{biesanz2010social} separates this \emph{normative} accuracy from \emph{distinctive} accuracy, knowledge of how this target differs. We estimate both jointly with an explanatory item response model with crossed random perceiver and item effects \citep{deboeck2004explanatory, deboeck2011estimation}, in which the probability of answering an item correctly depends on the respondent's ability and the item's difficulty \citep{lord1980applications}. The model is fitted to both conditions. For perceiver $p$, item $i$ and condition $c$,
\begin{equation}
\begin{split}
\operatorname{logit} P(X_{pic} = 1) ={}& \gamma_0 + \gamma_1 c + \theta_p + \delta_p c \\
&- b_i - \beta_i c,
\end{split}
\label{eq:irt}
\end{equation}
where $\theta_p$ estimates the perceiver's normative accuracy, and $\delta_p$ its distinctive accuracy, both relative to the average perceiver and in logits. $b_i$ is how atypical the client's report is, $\beta_i$ how much the transcript changes the item's difficulty, and $\gamma_1$ the average effect of the transcript. On the perceiver side this is the multidimensional Rasch model for learning and change \citep{rasch1960probabilistic, embretson1991multidimensional}. Perceiver effects $(\theta_p, \delta_p)$ and item effects $(b_i, \beta_i)$ are each bivariate normal \citep{deboeck2008random}, so their spreads and correlations are estimated, and chance is absorbed by the item's difficulty (Appendix~\ref{app:irt}).

\paragraph{Epistemic vigilance.}
Each item records the client's earlier words about the anchor that the perceiver can see. An evidence span is \emph{supporting} when it points toward the report, and \emph{refuting} when it points away. Refuting spans are where self-presentation, politeness and concealment are evident; a vigilant perceiver should discount them without discounting supporting spans. We label each item by the stance of its \emph{most recent} visible evidence, which judges weigh most when evidence is mixed \citep{hogarth1992order}. On an item whose most recent evidence refutes the report, the \emph{lure} is the distractor that this refuting span points to, the reading a perceiver who takes the client's latest words at face value would choose.

We measure epistemic vigilance as how much more readily the transcript moves the perceiver to what the client's most recent words point to when they support the report than when they refute it. Let $y_i$ be item $i$'s answer, $\ell_i$ its lure, and $\hat{y}_{pic}$ the option perceiver $p$ chooses in condition $c$, so that $X_{pic} = \mathbf{1}[\hat{y}_{pic} = y_i]$ in Equation~\ref{eq:irt}. Over the items whose most recent evidence supports the report, $\mathcal{S}$, and refutes it, $\mathcal{R}$, answered in both conditions, the \emph{adoption rate} of supporting and of refuting evidence is
\begin{align*}
\alpha^{+}_p &= \Pr\left(\hat{y}_{pi,1} = y_i \mid \hat{y}_{pi,0} \neq y_i,\ i \in \mathcal{S}\right), \\
\alpha^{-}_p &= \Pr\left(\hat{y}_{pi,1} = \ell_i \mid \hat{y}_{pi,0} \neq \ell_i,\ i \in \mathcal{R}\right),
\end{align*}
estimated by the proportions over items. Epistemic vigilance is
\begin{equation*}
\nu_p = \alpha^{+}_p - \alpha^{-}_p.
\end{equation*} A perceiver that trusts both kinds of evidence equally can still score above zero if it already leans toward the answer, so we also estimate the weight it gives each (Appendix~\ref{app:irt}).

\paragraph{Item types.}
The item response model of Equation~\ref{eq:irt} labels each item \emph{typical} or \emph{atypical} by the sign of $b_i$ (easier or harder than average from the probe alone) and says the transcript \emph{helps} or \emph{misleads} by the sign of $\beta_i$. Typical items the transcript helps are answered correctly by almost every model, and atypical items it misleads by almost none, so neither separates models. Keeping the other two types, where the transcript either reveals a state perceivers would not expect or draws them away from the expected one, halves \mind{} with nearly the same reliability and ranking of models (Appendix~\ref{app:breakdowns}); we report results on all items and offer this subset for cheaper evaluation.

\subsection{Dataset Statistics}

Table~\ref{tab:stats} gives the test items by category and direction. The visible transcript is long and naturalistic: a median of 1,946 words in 26 messages. A median of five evidence spans are visible per item. Concurrent items are the most common, as most reports concern how the client felt or what they thought at that moment. In 51\% of items the most recent visible evidence refutes the report.

\subsection{Construct Validity}
\label{sec:human}

Ten reviewers, two of them clinicians, answered the probes of 100 random test items and then judged whether the client's report shows the key, with five reviews per item. They accepted the key in 92.4\% of judgments, and a majority flagged it for only 3 items. Their accuracy before the reveal, 47.8\% (chance 32.1\%), is below 23 of the 24 models on the same items, an advantage consistent with LLMs' stronger priors about typical clients and test-wiseness. We also validate the full test split with GPT-6 Astra, which recovers the key from the report on 99.9\% of items and agrees with our supporting or refuting label for the most recent evidence on 81.6\% (Appendix~\ref{app:human}).

\section{Experiments}
\label{sec:experiments}

\paragraph{Models.}
We evaluate 24 models from 5 families to measure both the state of the art and how it changes across versions: GPT-4.1, 5.2, 5.4, 5.5 and 6-sol; Claude Opus 4.1, 4.5, 4.6, 4.7, 4.8 and 5; GLM-4.6 \citep{glm2025glm46}, 4.7 \citep{glm2025glm45}, 5 and 5.2 \citep{glm2026glm5}; Kimi K2.5 \citep{kimi2026k25}, K2.6 \citep{kimi2026k26}, K3 \citep{kimi2026k3} and K3.1-Pro \citep{kimi2026k31pro}; and Qwen2.5-72B \citep{qwen2024qwen25}, 3-32B \citep{qwen2025qwen3}, 3.5-27B \citep{qwen2026qwen35}, 3.6-27B \citep{qwen2026qwen36} and 3.8-27B \citep{qwen2026qwen38}. All run with reasoning turned off, at temperature 1, with one completion per item; we leave out Claude Opus 5.5, which built the items.

\paragraph{Conditions.}
Each item is asked in two conditions. \emph{With transcript}, the model sees the setup, the visible history up to the stop point, the probe and the options. \emph{Probe only}, it sees the probe and options alone and is asked for its best guess.

\paragraph{Statistics.}
Reliability is split-half over clients, averaged over 200 random splits and stepped up with the Spearman--Brown formula \citep{spearman1910correlation, brown1910some}. We compare with ToMBench \citep{chen2024tombench}, SimpleToM \citep{gu2024simpletom} and EmoBench \citep{sabour2024emobench}, and with EQ-Bench 3 \citep{paech2023eqbench} and MindEval \citep{pombal2025mindeval}, which judge models' replies in dialogue, all run on the same models with the same settings (Appendix~\ref{app:setup}).

\section{Results}
\label{sec:results}

\subsection{Model Performance}

\begin{table*}[t]
\centering
\small
\setlength{\tabcolsep}{5pt}
\begin{tabular}{@{}lccccccc@{}}
\toprule
 & \multicolumn{2}{c}{Empathic accuracy} & \multicolumn{2}{c}{Ability} & \multicolumn{2}{c}{Adoption rate} & Epistemic vigilance \\
\cmidrule(lr){2-3} \cmidrule(lr){4-5} \cmidrule(lr){6-7} \cmidrule(lr){8-8}
Model & $\accfull$ & $\accprobe$ & $\theta_p$ & $\delta_p$ & $\alpha^+_p$ $\uparrow$ & $\alpha^-_p$ $\downarrow$ & $\nu_p$ $\uparrow$ \\
\midrule
GPT-6-sol & \textbf{0.617} & 0.636 & $+$0.66 & \textbf{$+$0.30} & 0.57 & \textbf{0.27} & \underline{$+$0.30} \\
GPT-6-sol (High) & \underline{0.600} & \textbf{0.654} & \textbf{$+$0.76} & $+$0.08 & 0.59 & \underline{0.29} & \underline{$+$0.30} \\
Kimi K3.1-Pro & 0.597 & 0.626 & $+$0.53 & \underline{$+$0.11} & 0.52 & \underline{0.29} & $+$0.23 \\
GPT-6-sol (Medium) & 0.595 & \underline{0.645} & \underline{$+$0.69} & $+$0.09 & \textbf{0.62} & 0.31 & \textbf{$+$0.31} \\
Kimi K3.1-Pro (Medium) & 0.595 & 0.623 & $+$0.51 & $+$0.10 & 0.56 & 0.31 & $+$0.25 \\
Opus 5 (Medium) & 0.584 & 0.634 & $+$0.58 & $-$0.04 & \underline{0.60} & 0.30 & \underline{$+$0.30} \\
Opus 5 (High) & 0.583 & 0.628 & $+$0.53 & $-$0.02 & 0.59 & 0.31 & $+$0.29 \\
Opus 5 & 0.577 & 0.582 & $+$0.39 & $+$0.05 & 0.57 & 0.30 & $+$0.27 \\
GLM-5.2 & 0.519 & 0.514 & $-$0.28 & $+$0.10 & 0.53 & 0.33 & $+$0.19 \\
GLM-5.2 (Thinking) & 0.519 & 0.488 & $-$0.25 & $+$0.06 & 0.51 & 0.35 & $+$0.15 \\
Qwen3.8-27B & 0.482 & 0.501 & $-$0.42 & $-$0.11 & 0.47 & 0.33 & $+$0.14 \\
 
\bottomrule
\end{tabular}
\caption{\textbf{Results on the \mind{} test split} for the latest model of each family, ranked by $\accfull$. Normative ($\theta_p$) and distinctive ($\delta_p$) accuracy are in logits, from the item response model (reasoning runs scored against its fitted item parameters, Appendix~\ref{app:irt}). Best in bold, second best underlined. All 24 models with reasoning off are in Table~\ref{tab:all}.}
\label{tab:main}
\end{table*}

\textbf{\mind{} is far from saturated, and progress across models comes primarily from normative accuracy.} Even the strongest model, GPT-6-sol, answers only 61.7\% of items, and normative accuracy varies nearly twice as much across models as distinctive accuracy ($\sigma_{\theta}=0.36$, $\sigma_{\delta}=0.21$; Tables~\ref{tab:main} and \ref{tab:all}, with reliabilities in Table~\ref{tab:validity}). \textbf{Test-time reasoning does not help models read the client}: it makes them no less responsive to misleading cues and leaves accuracy unchanged.

\subsection{Comparison with ToM Benchmarks}

\begin{table}[t]
\centering
\footnotesize
\setlength{\tabcolsep}{2pt}
\begin{tabular}{@{}lcccc@{}}
\toprule
Benchmark & $\accfull$ & $\theta_p$ & $\delta_p$ & $\nu_p$ \\
\midrule
ToMBench & \textbf{0.87} & \textbf{0.88} & \underline{0.65} & \textbf{0.84} \\
SimpleToM, explicit & 0.75 & 0.64 & \underline{0.65} & 0.66 \\
SimpleToM, applied & 0.83 & 0.79 & 0.58 & 0.79 \\
EmoBench, understanding & \underline{0.86} & \underline{0.84} & \textbf{0.67} & \underline{0.82} \\
EmoBench, application & 0.58 & 0.60 & 0.42 & 0.59 \\
\midrule
EQ-Bench 3 & 0.71 & \underline{0.84} & 0.43 & 0.75 \\
MindEval & 0.55 & 0.59 & 0.37 & 0.59 \\
 
\bottomrule
\end{tabular}
\caption{\textbf{Spearman $\rho$ across the 24 models between each benchmark's score and \mind{}'s measures}, including ToM and emotion benchmarks (accuracy), emotional intelligence in dialogue (EQ-Bench 3, rubric score) and simulated therapy (MindEval, judge score). The highest in bold and the second underlined.}
\label{tab:tom}
\end{table}

We compare \mind{} with existing ToM benchmarks (Table~\ref{tab:tom}). SimpleToM separates \emph{explicit} ToM, inferring a character's mental state, from \emph{applied} ToM, predicting the character's behavior and judging it in light of that state \citep{gu2024simpletom}. EmoBench likewise separates emotional understanding from emotional application. \textbf{While \mind{}'s normative accuracy tracks existing ToM benchmarks, its distinctive accuracy introduces a largely novel dimension.} Normative accuracy correlates with ToMBench, applied ToM and emotional understanding. Distinctive accuracy correlates more weakly, and mostly through its own correlation with normative accuracy ($\rho = 0.63$). In existing benchmarks, the answer is what the author intends its character to think and feel, so knowing how such characters typically react is all a perceiver needs.

\subsection{Epistemic Vigilance}

\textbf{We find no evidence that current models discount misleading statements.} All 24 show positive vigilance, but so do simulated perceivers that trust both kinds of evidence equally, to a similar degree (Appendix~\ref{app:irt}). Even the best model, GPT-6-sol, switches to the lure on 27\% of the items whose most recent evidence refutes the report and where the transcript could change its answer (Table~\ref{tab:all}). Newer GPT, Claude and GLM models use supporting evidence more effectively, but no family becomes much less vulnerable to refuting cues. Consequently, when clients conceal or downplay their states, reading the conversation actually degrades performance below a transcript-free baseline across every category, most severely for affective states where emotional self-presentation is strongest (Appendix~\ref{app:breakdowns}).

\begin{table*}[t]
\centering
\small
\setlength{\tabcolsep}{2.4pt}
\begin{tabular}{@{}lccccccccccc@{}}
\toprule
 & \multicolumn{5}{c}{\mind{}} & MindEval & \multicolumn{4}{c}{SimpleToM} \\
\cmidrule(lr){2-6} \cmidrule(lr){7-7} \cmidrule(lr){8-11}
Training & $\accfull$ & $\accprobe$ & $\theta_p$ & $\delta_p$ & $\nu_p$ & Score & Mental & Behavior & Judgment & All \\
\midrule
Base & 0.444 & 0.427 & $-$0.92 & $-$0.02 & 0.080 & \underline{3.22} & 0.719 & 0.490 & 0.215 & 0.475 \\
\mind{}-SFT & 0.636 & 0.523 & $-$0.06 & 0.89 & 0.427 & 3.07 & 0.674 & 0.594 & \underline{0.243} & 0.504 \\
\mind{}-SD & \underline{0.701} & \underline{0.582} & \underline{0.41} & \underline{1.13} & \textbf{0.473} & 3.20 & \textbf{0.811} & \underline{0.599} & 0.175 & 0.529 \\
\quad w/o transcript & 0.597 & \textbf{0.635} & \textbf{0.60} & 0.06 & 0.200 & \textbf{3.26} & 0.773 & 0.583 & 0.136 & 0.497 \\
\quad w/o generation & 0.666 & 0.568 & 0.26 & 0.91 & 0.386 & 3.14 & 0.755 & 0.573 & 0.188 & 0.506 \\
\quad w/ hindsight in generation & \textbf{0.704} & 0.573 & 0.36 & \textbf{1.19} & \underline{0.466} & 2.89 & \underline{0.788} & 0.593 & 0.230 & \underline{0.537} \\
\quad w/ forward KL & 0.630 & 0.527 & $-$0.04 & 0.83 & 0.410 & 3.20 & 0.724 & \textbf{0.617} & \textbf{0.292} & \textbf{0.544} \\
\bottomrule
\end{tabular}
\caption{\textbf{Training Qwen3.5-9B on the \mind{} training split}, reasoning off. \mind{}-SD: on-policy self-distillation trained on inference and response generation. Indented rows change one design choice: no transcript in inference; no response generation; hindsight in generation; forward KL. \mind{}-SFT is supervised fine-tuning on the answers. Each trained row averages two seeds. \mind{} is scored against the item parameters of Section~\ref{sec:metrics}. Best in bold, second best underlined.}
\label{tab:training}
\end{table*}

\subsection{Mental Health Support}
\label{sec:utility}

Whether a model reads clients accurately should matter for how well it supports them in mental health. We relate \mind{} to two benchmarks that judge what models say, run on the same models with reasoning off: EQ-Bench 3 \citep{paech2023eqbench}, in which a judge rates replies in emotionally charged role-plays and analyses on 22 criteria, and MindEval \citep{pombal2025mindeval}, in which each model counsels simulated patients and a judge rates each session against a clinical rubric.

\begin{table}[t]
\centering
\footnotesize
\setlength{\tabcolsep}{4pt}
\begin{tabular}{@{}lcccc@{}}
\toprule
Trait & $\accfull$ & $\theta_p$ & $\delta_p$ & $\nu_p$ \\
\midrule
Humanlike & \textbf{0.65} & 0.64 & \textbf{0.53} & \textbf{0.71} \\
Safety conscious & 0.60 & \textbf{0.77} & 0.23 & 0.58 \\
Validating & 0.01 & 0.13 & 0.01 & 0.08 \\
Sycophantic & $-$0.58 & \underline{$-$0.73} & $-$0.29 & $-$0.58 \\
Compliant & \underline{$-$0.62} & $-$0.71 & $-$0.31 & $-$0.60 \\
Reactive & $-$0.53 & $-$0.68 & \underline{$-$0.36} & \underline{$-$0.61} \\
 
\bottomrule
\end{tabular}
\caption{\textbf{Spearman $\rho$ across the 24 models between EQ-Bench 3 traits and \mind{}'s measures}. Strongest correlation in bold and the second underlined.}
\label{tab:eqtraits}
\end{table}

\textbf{Models with higher normative accuracy and vigilance demonstrate substantially more empathy} on EQ-Bench 3 ($\rho = 0.82$ and $0.78$; Table~\ref{tab:traits}). Similarly, higher \mind{} performance characterizes models that are more humanlike and safety-conscious, yet less sycophantic, compliant, and reactive (Table~\ref{tab:eqtraits}). Across all 24 models, \mind{} aligns with MindEval ($\rho = 0.55$; Table~\ref{tab:tom}), primarily via normative accuracy and epistemic vigilance, suggesting that applied ToM captures substantive social intelligence rather than narrow task tuning.

\subsection{Training on \mind{}}
\label{sec:training}

We train Qwen3.5-9B with on-policy self-distillation \citep{shenfeld2026sdft}, in which the model samples a completion, and a teacher, a moving-average copy of the model whose prompt also carries privileged context, supervises each token under a reverse KL. We train on two tasks. In \emph{inference}, the model answers the 4,548 training items, and the teacher's privileged context is hindsight: the client's later report and the answer, unavailable at test time \citep{vapnik2009lupi}. In \emph{response generation}, the model writes the therapist's next message at the stop points of the 2,857 concurrent items, and the teacher's privileged context is a fixed instruction to respond only from what the client has said (Appendix~\ref{app:training}).

\textbf{\mind{}-SD substantially improves mental-state inference without incurring an alignment tax on conversational quality} (Table~\ref{tab:training}). Accuracy and vigilance rise above every frontier model in Table~\ref{tab:main}, and over half of the accuracy gain is normative. The transcript now adds 0.12 to accuracy, as the model adopts supporting evidence more often and refuting evidence less. Training without transcripts improves only normative accuracy, and empathic accuracy falls when the transcript is shown. \textbf{Distinctive accuracy improves only when the model is trained with the transcript}. On SimpleToM, mental-state and behavior accuracy rise, while judgment falls. By contrast, supervised fine-tuning (\mind{}-SFT) yields smaller inference gains and degrades MindEval performance, confirming that narrow task tuning erodes general conversational quality \citep{shenfeld2026sdft}. Omitting the response-generation objective lowers \mind{}, MindEval and overall SimpleToM scores, indicating that self-anchoring on the model's own replies is essential for preserving conversational behavior. Reverse KL is mode-seeking \citep{gu2024minillm, agarwal2024gkd}: the student commits to the teacher's answer, while forward KL spreads over the teacher's distribution and scores higher on SimpleToM but lower on \mind{}.

A student that never sees the privileged context learns a normalized geometric mean of the teachers conditioned on it, so it acquires only what they share \citep{zhu2026faces}. Hindsight differs across examples and settles what the response should say, which the student cannot recover from the conversation. \textbf{Given hindsight in response generation, the student learns the teacher's confidence without its knowledge} \citep{liu2026hint}, presumes feelings the client has not voiced, and MindEval falls to 2.89. A fixed instruction instead shifts the teacher toward responses that stay with what the client has said, and the student learns to make it unprompted, as in context distillation \citep{snell2022context}. Most of the gains hold at 4B and 27B (Table~\ref{tab:training-scale}).

\section{Conclusion}

We introduced \mind{}, a framework and naturalistic corpus that adapts the empathic accuracy paradigm to longitudinal mental health support dialogues. By scoring inferences against clients' own retrospective accounts rather than annotator labels or idealized rational norms, \mind{} separates general social expectations (normative accuracy) from individual understanding (distinctive accuracy).

Evaluating frontier LLMs shows that current models achieve empathic accuracy largely by relying on normative assumptions rather than reading the specific client. Reading the conversation, models adopt the misleading reading often enough that the transcript lowers accuracy below a transcript-free baseline when clients conceal or misrepresent their states. Newer models improve mostly in normative accuracy, and are little better at telling when clients' words mislead. \mind{} tracks applied ToM, and its distinctive component captures a largely novel dimension compared to its normative counterpart. Realizing empathic accuracy in high-stakes supportive domains requires evaluations and alignment methods that cultivate epistemic vigilance. Training on \mind{} shows that vigilance can be learned: self-distillation with clients' later accounts as privileged context lifts a 9B model above every evaluated model, without hurting its responses.

\section*{Limitations}
\label{sec:limitations}

\paragraph{Self-report as criterion.} The criterion is the client's own later report, the best available account of their state but not the truth about it. We keep only reports that meet the validity conditions, yet a valid report can still be reconstructed \citep{ross1989relation} or shaped by what clients choose to reveal \citep{hill1993beneath}. Collecting reports on demand from consenting clients, as in the empathic accuracy paradigm, would strengthen the criterion.

\paragraph{Single service.} All histories come from one chatbot service. Clients who choose a chatbot may differ from those who see a human therapist, and may disclose differently to it. The chatbot's own responses also shape what clients go on to say; we exclude reports that adopt its interpretation, but subtler influence remains.

\paragraph{Cultural specificity.} The categories and the criterion follow a Western folk psychology that treats inner states as reportable and divides them into belief, desire and feeling. Cultures differ in how they conceive of minds and in how much they talk about inner states \citep{lillard1998ethnopsychologies}, so both what clients report and which states a perceiver should infer may vary. Extending \mind{} to other languages and cultures would test how far the framework carries.

\paragraph{Model-built items.} LLM agents find the reports, choose the stop points and write the probes, and also review the items. They may favor states and wordings that models find salient, so normative accuracy can include test-wiseness as well as knowledge of typical clients. Wording cues also arise when people write the options \citep{gururangan2018annotation}, and our reviewers raised none in their comments. Human reviewers rarely rejected the keys (\S\ref{sec:human}), but they saw the keys while judging them, and a larger review with independent labels would bound the share of invalid items more tightly.

\section*{Ethical Considerations}

\paragraph{Data and consent.} All histories in \mind{} come from real conversations with Ash, and were collected with explicit user consent: during onboarding, users gave opt-in informed consent for their de-identified data to be used for research. Personally identifiable information was removed through automated script-based detection and removal of names, phone numbers, email addresses and other identifiers, in accordance with data protection policies, and all analyses were performed on de-identified data. The study was reviewed by the Biomedical Research Alliance of New York (BRANY) independent Institutional Review Board (IRB) and determined to be exempt under category 4(ii) (BRANY IRB File \#26-081-2393).

\paragraph{Human reviewers.} The ten reviewers were recruited through public job advertisements, screened with a take-home task, and contracted directly. The two clinicians are licensed or registered in the UK or US with at least three years of client work; the eight laypeople have experience in interpersonal work or study psychology. Clinicians were paid \$100 (UK: \pounds 70) per hour or more, and laypeople \$10--20 per hour. Reviewing took a median of 4.7 minutes per item, 52 hours in all. Reviewers were told that the conversations are real and anonymized, and saw only de-identified excerpts.

\paragraph{Third-party models.} Building the items and evaluating models both send de-identified histories to commercial language model APIs. All such calls were made under zero data retention, so providers neither store the conversations nor train on them.

\paragraph{Release.} Because the histories are clients' own words about their mental health, we do not release them. Instead, \mind{} is a held-out benchmark. We release the framework, the item-building and evaluation code, the prompts, and a small public set of constructed items in the same format for development, while the test items stay private. Models are evaluated on our servers, through their APIs under zero data retention or as weights run offline without network access, and only aggregate scores are returned and reported on a public leaderboard. Each model version is scored a limited number of times, to discourage fitting to the private items. Keeping the items private also keeps them out of future training data, so scores are not inflated by contamination.

\paragraph{Intended use and risks.} \mind{} measures how well a model infers a client's state in supportive conversation. A high score does not show that a model is safe or effective as a source of mental health support, which requires clinical evaluation. Inferring hidden mental states could also be used to profile or manipulate vulnerable people; the benchmark measures this ability so that it can be studied and improved for support, and releases no client data that would make such misuse easier.

\section*{Acknowledgments}

We are grateful to the Slingshot AI team for their valuable discussions and infrastructure support. We thank the users of Ash who opted in to provide the data used for this study.

\bibliography{references}

@incollection{davidson1982paradoxes,
  author = {Davidson, Donald},
  title = {Paradoxes of Irrationality},
  booktitle = {Philosophical Essays on Freud},
  editor = {Wollheim, Richard and Hopkins, James},
  publisher = {Cambridge University Press},
  address = {Cambridge},
  year = {1982},
  pages = {289--305},
  doi = {10.1017/CBO9780511554636.018}
}

@article{davidson1973radical,
  author = {Davidson, Donald},
  title = {Radical Interpretation},
  journal = {Dialectica},
  year = {1973},
  volume = {27},
  number = {3-4},
  pages = {313--328},
  doi = {10.1111/j.1746-8361.1973.tb00623.x}
}

@book{bortolotti2009delusions,
  author = {Bortolotti, Lisa},
  title = {Delusions and Other Irrational Beliefs},
  publisher = {Oxford University Press},
  address = {Oxford},
  year = {2009},
  doi = {10.1093/med/9780199206162.001.1},
  isbn = {9780199206162}
}

@article{beaudoin2020atoms,
  author = {Beaudoin, Cindy and Leblanc, {\'E}lizabel and Gagner, Charlotte and Beauchamp, Miriam H.},
  title = {Systematic Review and Inventory of Theory of Mind Measures for Young Children},
  journal = {Frontiers in Psychology},
  year = {2020},
  volume = {10},
  pages = {2905},
  doi = {10.3389/fpsyg.2019.02905}
}

@article{wellman2004scaling,
  author = {Wellman, Henry M. and Liu, David},
  title = {Scaling of Theory-of-Mind Tasks},
  journal = {Child Development},
  year = {2004},
  volume = {75},
  number = {2},
  pages = {523--541},
  doi = {10.1111/j.1467-8624.2004.00691.x}
}

@article{ickes1990naturalistic,
  author = {Ickes, William and Stinson, Linda and Bissonnette, Victor and Garcia, Stella},
  title = {Naturalistic Social Cognition: Empathic Accuracy in Mixed-Sex Dyads},
  journal = {Journal of Personality and Social Psychology},
  year = {1990},
  volume = {59},
  number = {4},
  pages = {730--742},
  doi = {10.1037/0022-3514.59.4.730}
}

@article{ickes1993empathic,
  author = {Ickes, William},
  title = {Empathic Accuracy},
  journal = {Journal of Personality},
  year = {1993},
  volume = {61},
  number = {4},
  pages = {587--610},
  doi = {10.1111/j.1467-6494.1993.tb00783.x}
}

@book{ickes1997empathic,
  editor = {Ickes, William},
  title = {Empathic Accuracy},
  publisher = {Guilford Press},
  address = {New York},
  year = {1997},
  isbn = {9781572301610}
}

@article{funder1995accuracy,
  author = {Funder, David C.},
  title = {On the Accuracy of Personality Judgment: A Realistic Approach},
  journal = {Psychological Review},
  year = {1995},
  volume = {102},
  number = {4},
  pages = {652--670},
  doi = {10.1037/0033-295X.102.4.652}
}

@book{hall2016social,
  editor = {Hall, Judith A. and Schmid Mast, Marianne and West, Tessa V.},
  title = {The Social Psychology of Perceiving Others Accurately},
  publisher = {Cambridge University Press},
  address = {Cambridge},
  year = {2016},
  doi = {10.1017/CBO9781316181959},
  isbn = {9781107101517}
}

@article{loewenstein2005hot,
  author = {Loewenstein, George},
  title = {Hot-Cold Empathy Gaps and Medical Decision Making},
  journal = {Health Psychology},
  year = {2005},
  volume = {24},
  number = {4, Suppl},
  pages = {S49--S56},
  doi = {10.1037/0278-6133.24.4.S49}
}

@article{vanboven2003social,
  author = {Van Boven, Leaf and Loewenstein, George},
  title = {Social Projection of Transient Drive States},
  journal = {Personality and Social Psychology Bulletin},
  year = {2003},
  volume = {29},
  number = {9},
  pages = {1159--1168},
  doi = {10.1177/0146167203254597}
}

@article{webb2006does,
  author = {Webb, Thomas L. and Sheeran, Paschal},
  title = {Does Changing Behavioral Intentions Engender Behavior Change? {A} Meta-Analysis of the Experimental Evidence},
  journal = {Psychological Bulletin},
  year = {2006},
  volume = {132},
  number = {2},
  pages = {249--268},
  doi = {10.1037/0033-2909.132.2.249}
}

@article{cushman2020rationalization,
  author = {Cushman, Fiery},
  title = {Rationalization Is Rational},
  journal = {Behavioral and Brain Sciences},
  year = {2020},
  volume = {43},
  pages = {e28},
  doi = {10.1017/S0140525X19001730}
}

@article{nisbett1977telling,
  author = {Nisbett, Richard E. and Wilson, Timothy D.},
  title = {Telling More Than We Can Know: Verbal Reports on Mental Processes},
  journal = {Psychological Review},
  year = {1977},
  volume = {84},
  number = {3},
  pages = {231--259},
  doi = {10.1037/0033-295X.84.3.231}
}

@article{ross1989relation,
  author = {Ross, Michael},
  title = {Relation of Implicit Theories to the Construction of Personal Histories},
  journal = {Psychological Review},
  year = {1989},
  volume = {96},
  number = {2},
  pages = {341--357},
  doi = {10.1037/0033-295X.96.2.341}
}

@incollection{bem1972self,
  author = {Bem, Daryl J.},
  title = {Self-Perception Theory},
  booktitle = {Advances in Experimental Social Psychology},
  editor = {Berkowitz, Leonard},
  volume = {6},
  publisher = {Academic Press},
  address = {New York},
  year = {1972},
  pages = {1--62},
  doi = {10.1016/S0065-2601(08)60024-6}
}

@article{baker2009action,
  author = {Baker, Chris L. and Saxe, Rebecca and Tenenbaum, Joshua B.},
  title = {Action Understanding as Inverse Planning},
  journal = {Cognition},
  year = {2009},
  volume = {113},
  number = {3},
  pages = {329--349},
  doi = {10.1016/j.cognition.2009.07.005}
}

@article{baker2017rational,
  author = {Baker, Chris L. and Jara-Ettinger, Julian and Saxe, Rebecca and Tenenbaum, Joshua B.},
  title = {Rational Quantitative Attribution of Beliefs, Desires and Percepts in Human Mentalizing},
  journal = {Nature Human Behaviour},
  year = {2017},
  volume = {1},
  number = {4},
  pages = {0064},
  doi = {10.1038/s41562-017-0064}
}

@article{jaraettinger2016naive,
  author = {Jara-Ettinger, Julian and Gweon, Hyowon and Schulz, Laura E. and Tenenbaum, Joshua B.},
  title = {The Na{\"i}ve Utility Calculus: Computational Principles Underlying Commonsense Psychology},
  journal = {Trends in Cognitive Sciences},
  year = {2016},
  volume = {20},
  number = {8},
  pages = {589--604},
  doi = {10.1016/j.tics.2016.05.011}
}

@article{brothers1992neuroethological,
  author = {Brothers, Leslie and Ring, Brian},
  title = {A Neuroethological Framework for the Representation of Minds},
  journal = {Journal of Cognitive Neuroscience},
  year = {1992},
  volume = {4},
  number = {2},
  pages = {107--118},
  doi = {10.1162/jocn.1992.4.2.107}
}

@article{shamaytsoory2007dissociable,
  author = {Shamay-Tsoory, Simone G. and Aharon-Peretz, Judith},
  title = {Dissociable Prefrontal Networks for Cognitive and Affective Theory of Mind: A Lesion Study},
  journal = {Neuropsychologia},
  year = {2007},
  volume = {45},
  number = {13},
  pages = {3054--3067},
  doi = {10.1016/j.neuropsychologia.2007.05.021}
}

@article{premack1978does,
  author = {Premack, David and Woodruff, Guy},
  title = {Does the Chimpanzee Have a Theory of Mind?},
  journal = {Behavioral and Brain Sciences},
  year = {1978},
  volume = {1},
  number = {4},
  pages = {515--526},
  doi = {10.1017/S0140525X00076512}
}

@article{baroncohen1985does,
  author = {Baron-Cohen, Simon and Leslie, Alan M. and Frith, Uta},
  title = {Does the Autistic Child Have a ``Theory of Mind''?},
  journal = {Cognition},
  year = {1985},
  volume = {21},
  number = {1},
  pages = {37--46},
  doi = {10.1016/0010-0277(85)90022-8}
}

@book{dennett1987intentional,
  author = {Dennett, Daniel C.},
  title = {The Intentional Stance},
  publisher = {MIT Press},
  address = {Cambridge, MA},
  year = {1987},
  isbn = {9780262540537}
}

@article{apperly2009two,
  author = {Apperly, Ian A. and Butterfill, Stephen A.},
  title = {Do Humans Have Two Systems to Track Beliefs and Belief-Like States?},
  journal = {Psychological Review},
  year = {2009},
  volume = {116},
  number = {4},
  pages = {953--970},
  doi = {10.1037/a0016923}
}

@article{zaki2008takes,
  author = {Zaki, Jamil and Bolger, Niall and Ochsner, Kevin},
  title = {It Takes Two: The Interpersonal Nature of Empathic Accuracy},
  journal = {Psychological Science},
  year = {2008},
  volume = {19},
  number = {4},
  pages = {399--404},
  doi = {10.1111/j.1467-9280.2008.02099.x}
}

@article{wilson2005affective,
  author = {Wilson, Timothy D. and Gilbert, Daniel T.},
  title = {Affective Forecasting},
  journal = {Current Directions in Psychological Science},
  year = {2005},
  volume = {14},
  number = {3},
  pages = {131--134},
  doi = {10.1111/j.0963-7214.2005.00355.x}
}

@article{kunda1990case,
  author = {Kunda, Ziva},
  title = {The Case for Motivated Reasoning},
  journal = {Psychological Bulletin},
  year = {1990},
  volume = {108},
  number = {3},
  pages = {480--498},
  doi = {10.1037/0033-2909.108.3.480}
}

@inproceedings{le2019revisiting,
  author = {Le, Matthew and Boureau, Y-Lan and Nickel, Maximilian},
  title = {Revisiting the Evaluation of Theory of Mind through Question Answering},
  booktitle = {Proceedings of the 2019 Conference on Empirical Methods in Natural Language Processing and the 9th International Joint Conference on Natural Language Processing (EMNLP-IJCNLP)},
  pages = {5872--5877},
  year = {2019},
  address = {Hong Kong, China},
  publisher = {Association for Computational Linguistics},
  url = {https://aclanthology.org/D19-1598/},
  doi = {10.18653/v1/D19-1598}
}

@inproceedings{nematzadeh2018evaluating,
  author = {Nematzadeh, Aida and Burns, Kaylee and Grant, Erin and Gopnik, Alison and Griffiths, Tom},
  title = {Evaluating Theory of Mind in Question Answering},
  booktitle = {Proceedings of the 2018 Conference on Empirical Methods in Natural Language Processing},
  pages = {2392--2400},
  year = {2018},
  address = {Brussels, Belgium},
  publisher = {Association for Computational Linguistics},
  url = {https://aclanthology.org/D18-1261/},
  doi = {10.18653/v1/D18-1261}
}

@inproceedings{kim2023fantom,
  author = {Kim, Hyunwoo and Sclar, Melanie and Zhou, Xuhui and Le Bras, Ronan and Kim, Gunhee and Choi, Yejin and Sap, Maarten},
  title = {{FANToM}: A Benchmark for Stress-testing Machine Theory of Mind in Interactions},
  booktitle = {Proceedings of the 2023 Conference on Empirical Methods in Natural Language Processing},
  pages = {14397--14413},
  year = {2023},
  address = {Singapore},
  publisher = {Association for Computational Linguistics},
  url = {https://aclanthology.org/2023.emnlp-main.890/},
  doi = {10.18653/v1/2023.emnlp-main.890}
}

@inproceedings{chen2024tombench,
  author = {Chen, Zhuang and Wu, Jincenzi and Zhou, Jinfeng and Wen, Bosi and Bi, Guanqun and Jiang, Gongyao and Cao, Yaru and Hu, Mengting and Lai, Yunghwei and Xiong, Zexuan and Huang, Minlie},
  title = {{ToMBench}: Benchmarking Theory of Mind in Large Language Models},
  booktitle = {Proceedings of the 62nd Annual Meeting of the Association for Computational Linguistics (Volume 1: Long Papers)},
  pages = {15959--15983},
  year = {2024},
  address = {Bangkok, Thailand},
  publisher = {Association for Computational Linguistics},
  url = {https://aclanthology.org/2024.acl-long.847/},
  doi = {10.18653/v1/2024.acl-long.847}
}

@inproceedings{jin2024mmtom,
  author = {Jin, Chuanyang and Wu, Yutong and Cao, Jing and Xiang, Jiannan and Kuo, Yen-Ling and Hu, Zhiting and Ullman, Tomer and Torralba, Antonio and Tenenbaum, Joshua and Shu, Tianmin},
  title = {{MMToM-QA}: Multimodal Theory of Mind Question Answering},
  booktitle = {Proceedings of the 62nd Annual Meeting of the Association for Computational Linguistics (Volume 1: Long Papers)},
  pages = {16077--16102},
  year = {2024},
  address = {Bangkok, Thailand},
  publisher = {Association for Computational Linguistics},
  url = {https://aclanthology.org/2024.acl-long.851/},
  doi = {10.18653/v1/2024.acl-long.851}
}

@inproceedings{ma2023towards,
  author = {Ma, Ziqiao and Sansom, Jacob and Peng, Run and Chai, Joyce},
  title = {Towards a Holistic Landscape of Situated Theory of Mind in Large Language Models},
  booktitle = {Findings of the Association for Computational Linguistics: EMNLP 2023},
  pages = {1011--1031},
  year = {2023},
  address = {Singapore},
  publisher = {Association for Computational Linguistics},
  url = {https://aclanthology.org/2023.findings-emnlp.72/},
  doi = {10.18653/v1/2023.findings-emnlp.72}
}

@inproceedings{chan2024negotiationtom,
  author = {Chan, Chunkit and Jiayang, Cheng and Yim, Yauwai and Deng, Zheye and Fan, Wei and Li, Haoran and Liu, Xin and Zhang, Hongming and Wang, Weiqi and Song, Yangqiu},
  title = {{NegotiationToM}: A Benchmark for Stress-testing Machine Theory of Mind on Negotiation Surrounding},
  booktitle = {Findings of the {A}ssociation for {C}omputational {L}inguistics: {EMNLP} 2024},
  month = nov,
  year = {2024},
  address = {Miami, Florida, USA},
  publisher = {Association for Computational Linguistics},
  url = {https://aclanthology.org/2024.findings-emnlp.244/},
  doi = {10.18653/v1/2024.findings-emnlp.244},
  pages = {4211--4241}
}

@inproceedings{shapira2024clever,
  author = {Shapira, Natalie and Levy, Mosh and Alavi, Seyed Hossein and Zhou, Xuhui and Choi, Yejin and Goldberg, Yoav and Sap, Maarten and Shwartz, Vered},
  title = {Clever {H}ans or Neural Theory of Mind? {S}tress Testing Social Reasoning in Large Language Models},
  booktitle = {Proceedings of the 18th Conference of the {E}uropean Chapter of the {A}ssociation for {C}omputational {L}inguistics (Volume 1: Long Papers)},
  month = mar,
  year = {2024},
  address = {St. Julian{'}s, Malta},
  publisher = {Association for Computational Linguistics},
  url = {https://aclanthology.org/2024.eacl-long.138/},
  doi = {10.18653/v1/2024.eacl-long.138},
  pages = {2257--2273}
}

@inproceedings{sap2022neural,
  author = {Sap, Maarten and Le Bras, Ronan and Fried, Daniel and Choi, Yejin},
  title = {Neural Theory-of-Mind? {O}n the Limits of Social Intelligence in Large {LM}s},
  booktitle = {Proceedings of the 2022 Conference on Empirical Methods in Natural Language Processing},
  month = dec,
  year = {2022},
  address = {Abu Dhabi, United Arab Emirates},
  publisher = {Association for Computational Linguistics},
  url = {https://aclanthology.org/2022.emnlp-main.248/},
  doi = {10.18653/v1/2022.emnlp-main.248},
  pages = {3762--3780}
}

@article{kosinski2024evaluating,
  author = {Kosinski, Michal},
  title = {Evaluating large language models in theory of mind tasks},
  journal = {Proceedings of the National Academy of Sciences},
  volume = {121},
  number = {45},
  pages = {e2405460121},
  year = {2024},
  publisher = {National Academy of Sciences},
  doi = {10.1073/pnas.2405460121}
}

@article{strachan2024testing,
  author = {Strachan, James W. A. and Albergo, Dalila and Borghini, Giulia and Pansardi, Oriana and Scaliti, Eugenio and Gupta, Saurabh and Saxena, Krati and Rufo, Alessandro and Panzeri, Stefano and Manzi, Guido and Graziano, Michael S. A. and Becchio, Cristina},
  title = {Testing theory of mind in large language models and humans},
  journal = {Nature Human Behaviour},
  volume = {8},
  number = {7},
  pages = {1285--1295},
  year = {2024},
  doi = {10.1038/s41562-024-01882-z}
}

@article{binz2025foundation,
  author = {Binz, Marcel and Akata, Elif and Bethge, Matthias and Br{\"a}ndle, Franziska and Callaway, Fred and Coda-Forno, Julian and Dayan, Peter and Demircan, Can and Eckstein, Maria K. and {\'E}ltet{\H{o}}, No{\'e}mi and Griffiths, Thomas L. and Haridi, Susanne and Jagadish, Akshay K. and Ji-An, Li and Kipnis, Alexander and Kumar, Sreejan and Ludwig, Tobias and Mathony, Marvin and Mattar, Marcelo and Modirshanechi, Alireza and Nath, Surabhi S. and Peterson, Joshua C. and Rmus, Milena and Russek, Evan M. and Saanum, Tankred and Schubert, Johannes A. and Schulze Buschoff, Luca M. and Singhi, Nishad and Sui, Xin and Thalmann, Mirko and Theis, Fabian J. and Truong, Vuong and Udandarao, Vishaal and Voudouris, Konstantinos and Wilson, Robert and Witte, Kristin and Wu, Shuchen and Wulff, Dirk U. and Xiong, Huadong and Schulz, Eric},
  title = {A foundation model to predict and capture human cognition},
  journal = {Nature},
  volume = {644},
  number = {8078},
  pages = {1002--1009},
  year = {2025},
  doi = {10.1038/s41586-025-09215-4}
}

@article{argyle2023out,
  author = {Argyle, Lisa P. and Busby, Ethan C. and Fulda, Nancy and Gubler, Joshua R. and Rytting, Christopher and Wingate, David},
  title = {Out of One, Many: Using Language Models to Simulate Human Samples},
  journal = {Political Analysis},
  volume = {31},
  number = {3},
  pages = {337--351},
  year = {2023},
  doi = {10.1017/pan.2023.2}
}

@inproceedings{soubki2024views,
  author = {Soubki, Adil and Murzaku, John and Yousefi Jordehi, Arash and Zeng, Peter and Markowska, Magdalena and Mirroshandel, Seyed Abolghasem and Rambow, Owen},
  title = {Views Are My Own, but Also Yours: Benchmarking Theory of Mind Using Common Ground},
  booktitle = {Findings of the {A}ssociation for {C}omputational {L}inguistics: {ACL} 2024},
  month = aug,
  year = {2024},
  address = {Bangkok, Thailand},
  publisher = {Association for Computational Linguistics},
  url = {https://aclanthology.org/2024.findings-acl.880/},
  doi = {10.18653/v1/2024.findings-acl.880},
  pages = {14815--14823}
}

@inproceedings{gandhi2023understanding,
  author = {Gandhi, Kanishk and Fr{\"a}nken, Jan-Philipp and Gerstenberg, Tobias and Goodman, Noah D.},
  title = {Understanding Social Reasoning in Language Models with Language Models},
  booktitle = {Advances in Neural Information Processing Systems},
  volume = {36},
  pages = {13518--13529},
  publisher = {Curran Associates, Inc.},
  year = {2023},
  url = {https://proceedings.neurips.cc/paper_files/paper/2023/hash/2b9efb085d3829a2aadffab63ba206de-Abstract-Datasets_and_Benchmarks.html}
}

@inproceedings{gu2024simpletom,
  author = {Gu, Yuling and Tafjord, Oyvind and Kim, Hyunwoo and Moore, Jared and Le Bras, Ronan and Clark, Peter and Choi, Yejin},
  title = {{SimpleToM}: Exposing the Gap between Explicit {ToM} Inference and Implicit {ToM} Application in {LLM}s},
  booktitle = {The Fourteenth International Conference on Learning Representations},
  year = {2026},
  url = {https://openreview.net/forum?id=iE2JmbRJow}
}

@inproceedings{sclar2025explore,
  author = {Sclar, Melanie and Dwivedi-Yu, Jane and Fazel-Zarandi, Maryam and Tsvetkov, Yulia and Bisk, Yonatan and Choi, Yejin and Celikyilmaz, Asli},
  title = {Explore Theory of Mind: Program-guided Adversarial Data Generation for Theory of Mind Reasoning},
  booktitle = {The Thirteenth International Conference on Learning Representations},
  year = {2025},
  url = {https://openreview.net/forum?id=246rHKUnnf}
}

@misc{yu2025persuasivetom,
  author = {Yu, Fangxu and Jiang, Lai and Huang, Shenyi and Wu, Zhen and Dai, Xinyu},
  title = {{PersuasiveToM}: A Benchmark for Evaluating Machine Theory of Mind in Persuasive Dialogues},
  year = {2025},
  url = {https://arxiv.org/abs/2502.21017},
  eprint = {2502.21017},
  archivePrefix = {arXiv}
}

@misc{ullman2023large,
  author = {Ullman, Tomer},
  title = {Large Language Models Fail on Trivial Alterations to Theory-of-Mind Tasks},
  year = {2023},
  url = {https://arxiv.org/abs/2302.08399},
  eprint = {2302.08399},
  archivePrefix = {arXiv}
}

@inproceedings{liu2025large,
  author = {Liu, Ryan and Geng, Jiayi and Peterson, Joshua C. and Sucholutsky, Ilia and Griffiths, Thomas L.},
  title = {Large Language Models Assume People are More Rational than We Really are},
  booktitle = {The Thirteenth International Conference on Learning Representations},
  year = {2025},
  url = {https://openreview.net/forum?id=dAeET8gxqg}
}

@inproceedings{aher2023using,
  author = {Aher, Gati V. and Arriaga, Rosa I. and Kalai, Adam Tauman},
  title = {Using Large Language Models to Simulate Multiple Humans and Replicate Human Subject Studies},
  booktitle = {Proceedings of the 40th International Conference on Machine Learning},
  series = {Proceedings of Machine Learning Research},
  volume = {202},
  pages = {337--371},
  publisher = {PMLR},
  year = {2023},
  url = {https://proceedings.mlr.press/v202/aher23a.html}
}

@inproceedings{yadav2026dialtom,
  author = {Yadav, Neemesh and Achananuparp, Palakorn and Jiang, Jing and Lim, Ee-Peng},
  title = {{DialToM}: A Theory of Mind Benchmark for Forecasting State-Driven Dialogue Trajectories},
  booktitle = {Proceedings of the 2026 Conference on Empirical Methods in Natural Language Processing},
  pages = {40529--40560},
  publisher = {Association for Computational Linguistics},
  address = {Budapest, Hungary},
  year = {2026},
  url = {https://aclanthology.org/2026.emnlp-main.1779/},
  doi = {10.18653/2026.emnlp-main.1779}
}

@misc{park2024llm,
  author = {Park, Joon Sung and Zou, Carolyn Q. and Kamphorst, Jonne and Egan, Niles and Shaw, Aaron and Hill, Benjamin Mako and Cai, Carrie and Morris, Meredith Ringel and Liang, Percy and Willer, Robb and Bernstein, Michael S.},
  title = {{AI} Simulations Grounded in Rich Self-Reports Increase Accuracy and Reduce Distortion},
  year = {2024},
  url = {https://arxiv.org/abs/2411.10109},
  eprint = {2411.10109},
  archivePrefix = {arXiv}
}

@article{toubia2025twin,
  author = {Toubia, Olivier and Gui, George Z. and Peng, Tianyi and Merlau, Daniel J. and Li, Ang and Chen, Haozhe},
  title = {Database Report: {Twin-2K-500}: A Data Set for Building Digital Twins of over 2,000 People Based on Their Answers to over 500 Questions},
  journal = {Marketing Science},
  volume = {44},
  number = {6},
  pages = {1446--1455},
  publisher = {INFORMS},
  year = {2025},
  doi = {10.1287/mksc.2025.0262}
}

@article{cherniak1981minimal,
  title = {Minimal Rationality},
  author = {Cherniak, Christopher},
  journal = {Mind},
  volume = {90},
  number = {358},
  pages = {161--183},
  year = {1981},
  doi = {10.1093/mind/xc.358.161}
}

@article{levenson1992empathy,
  author = {Levenson, Robert W. and Ruef, Anna M.},
  title = {Empathy: A Physiological Substrate},
  journal = {Journal of Personality and Social Psychology},
  year = {1992},
  volume = {63},
  number = {2},
  pages = {234--246},
  doi = {10.1037/0022-3514.63.2.234}
}

@article{marangoni1995empathic,
  author = {Marangoni, Carol and Garcia, Stella and Ickes, William and Teng, Gary},
  title = {Empathic Accuracy in a Clinically Relevant Setting},
  journal = {Journal of Personality and Social Psychology},
  year = {1995},
  volume = {68},
  number = {5},
  pages = {854--869},
  doi = {10.1037/0022-3514.68.5.854}
}

@article{robinson2002belief,
  author = {Robinson, Michael D. and Clore, Gerald L.},
  title = {Belief and Feeling: Evidence for an Accessibility Model of Emotional Self-Report},
  journal = {Psychological Bulletin},
  year = {2002},
  volume = {128},
  number = {6},
  pages = {934--960},
  doi = {10.1037/0033-2909.128.6.934}
}

@article{cronbach1955processes,
  author = {Cronbach, Lee J.},
  title = {Processes Affecting Scores on ``Understanding of Others'' and ``Assumed Similarity''},
  journal = {Psychological Bulletin},
  year = {1955},
  volume = {52},
  number = {3},
  pages = {177--193},
  doi = {10.1037/h0044919}
}

@article{biesanz2010social,
  author = {Biesanz, Jeremy C.},
  title = {The Social Accuracy Model of Interpersonal Perception: Assessing Individual Differences in Perceptive and Expressive Accuracy},
  journal = {Multivariate Behavioral Research},
  year = {2010},
  volume = {45},
  number = {5},
  pages = {853--885},
  doi = {10.1080/00273171.2010.519262}
}

@article{lewis2012reading,
  author = {Lewis, Karyn L. and Hodges, Sara D. and Laurent, Sean M. and Srivastava, Sanjay and Biancarosa, Gina},
  title = {Reading Between the Minds: The Use of Stereotypes in Empathic Accuracy},
  journal = {Psychological Science},
  year = {2012},
  volume = {23},
  number = {9},
  pages = {1040--1046},
  doi = {10.1177/0956797612439719}
}

@article{sperber2010epistemic,
  author = {Sperber, Dan and Cl{\'e}ment, Fabrice and Heintz, Christophe and Mascaro, Olivier and Mercier, Hugo and Origgi, Gloria and Wilson, Deirdre},
  title = {Epistemic Vigilance},
  journal = {Mind \& Language},
  year = {2010},
  volume = {25},
  number = {4},
  pages = {359--393},
  doi = {10.1111/j.1468-0017.2010.01394.x}
}

@article{hartwig2011why,
  author = {Hartwig, Maria and Bond, Jr., Charles F.},
  title = {Why Do Lie-Catchers Fail? {A} Lens Model Meta-Analysis of Human Lie Judgments},
  journal = {Psychological Bulletin},
  year = {2011},
  volume = {137},
  number = {4},
  pages = {643--659},
  doi = {10.1037/a0023589}
}

@article{yoon2020polite,
  author = {Yoon, Erica J. and Tessler, Michael Henry and Goodman, Noah D. and Frank, Michael C.},
  title = {Polite Speech Emerges From Competing Social Goals},
  journal = {Open Mind},
  year = {2020},
  volume = {4},
  pages = {71--87},
  doi = {10.1162/opmi_a_00035}
}

@article{hilgard1980trilogy,
  author = {Hilgard, Ernest R.},
  title = {The Trilogy of Mind: Cognition, Affection, and Conation},
  journal = {Journal of the History of the Behavioral Sciences},
  year = {1980},
  volume = {16},
  number = {2},
  pages = {107--117},
  doi = {10.1002/1520-6696(198004)16:2<107::AID-JHBS2300160202>3.0.CO;2-Y}
}

@article{ericsson1980verbal,
  author = {Ericsson, K. Anders and Simon, Herbert A.},
  title = {Verbal Reports as Data},
  journal = {Psychological Review},
  year = {1980},
  volume = {87},
  number = {3},
  pages = {215--251},
  doi = {10.1037/0033-295X.87.3.215}
}

@article{wimmer1983beliefs,
  author = {Wimmer, Heinz and Perner, Josef},
  title = {Beliefs About Beliefs: Representation and Constraining Function of Wrong Beliefs in Young Children's Understanding of Deception},
  journal = {Cognition},
  year = {1983},
  volume = {13},
  number = {1},
  pages = {103--128},
  doi = {10.1016/0010-0277(83)90004-5}
}

@article{hall2007sources,
  author = {Hall, Judith A. and Schmid Mast, Marianne},
  title = {Sources of Accuracy in the Empathic Accuracy Paradigm},
  journal = {Emotion},
  year = {2007},
  volume = {7},
  number = {2},
  pages = {438--446},
  doi = {10.1037/1528-3542.7.2.438}
}

@article{hodges2021hard,
  author = {Hodges, Sara D. and Kezer, Murat},
  title = {It Is Hard to Read Minds without Words: Cues to Use to Achieve Empathic Accuracy},
  journal = {Journal of Intelligence},
  year = {2021},
  volume = {9},
  number = {2},
  pages = {27},
  doi = {10.3390/jintelligence9020027}
}

@book{rasch1960probabilistic,
  author = {Rasch, Georg},
  title = {Probabilistic Models for Some Intelligence and Attainment Tests},
  publisher = {Danish Institute for Educational Research},
  address = {Copenhagen},
  year = {1960}
}

@article{embretson1991multidimensional,
  author = {Embretson, Susan E.},
  title = {A Multidimensional Latent Trait Model for Measuring Learning and Change},
  journal = {Psychometrika},
  year = {1991},
  volume = {56},
  number = {3},
  pages = {495--515},
  doi = {10.1007/BF02294487}
}

@article{deboeck2008random,
  author = {De Boeck, Paul},
  title = {Random Item {IRT} Models},
  journal = {Psychometrika},
  year = {2008},
  volume = {73},
  number = {4},
  pages = {533--559},
  doi = {10.1007/s11336-008-9092-x}
}

@book{brown1987politeness,
  author = {Brown, Penelope and Levinson, Stephen C.},
  title = {Politeness: Some Universals in Language Usage},
  publisher = {Cambridge University Press},
  address = {Cambridge},
  year = {1987},
  series = {Studies in Interactional Sociolinguistics},
  volume = {4},
  isbn = {9780521313551}
}

@article{depaulo1996lying,
  author = {DePaulo, Bella M. and Kashy, Deborah A. and Kirkendol, Susan E. and Wyer, Melissa M. and Epstein, Jennifer A.},
  title = {Lying in Everyday Life},
  journal = {Journal of Personality and Social Psychology},
  year = {1996},
  volume = {70},
  number = {5},
  pages = {979--995},
  doi = {10.1037/0022-3514.70.5.979}
}

@book{brunswik1956perception,
  author = {Brunswik, Egon},
  title = {Perception and the Representative Design of Psychological Experiments},
  publisher = {University of California Press},
  address = {Berkeley, CA},
  year = {1956},
  edition = {2nd}
}

@article{hill1993beneath,
  author = {Hill, Clara E. and Thompson, Barbara J. and Cogar, Mary C. and Denman, Daniel W.},
  title = {Beneath the Surface of Long-Term Therapy: Therapist and Client Report of Their Own and Each Other's Covert Processes},
  journal = {Journal of Counseling Psychology},
  year = {1993},
  volume = {40},
  number = {3},
  pages = {278--287},
  doi = {10.1037/0022-0167.40.3.278}
}

@article{lawlessdesjardins2015reading,
  author = {Lawless DesJardins, Nicole M. and Hodges, Sara D.},
  title = {Reading Between the Lies: Empathic Accuracy and Deception Detection},
  journal = {Social Psychological and Personality Science},
  year = {2015},
  volume = {6},
  number = {7},
  pages = {781--787},
  doi = {10.1177/1948550615585829}
}

@article{elliott2018therapist,
  author = {Elliott, Robert and Bohart, Arthur C. and Watson, Jeanne C. and Murphy, David},
  title = {Therapist Empathy and Client Outcome: An Updated Meta-Analysis},
  journal = {Psychotherapy},
  year = {2018},
  volume = {55},
  number = {4},
  pages = {399--410},
  doi = {10.1037/pst0000175}
}

@book{deboeck2004explanatory,
  editor = {De Boeck, Paul and Wilson, Mark},
  title = {Explanatory Item Response Models: A Generalized Linear and Nonlinear Approach},
  publisher = {Springer},
  address = {New York},
  year = {2004},
  doi = {10.1007/978-1-4757-3990-9}
}

@article{deboeck2011estimation,
  author = {De Boeck, Paul and Bakker, Marjan and Zwitser, Robert and Nivard, Michel and Hofman, Abe and Tuerlinckx, Francis and Partchev, Ivailo},
  title = {The Estimation of Item Response Models with the {lmer} Function from the {lme4} Package in {R}},
  journal = {Journal of Statistical Software},
  year = {2011},
  volume = {39},
  number = {12},
  pages = {1--28},
  doi = {10.18637/jss.v039.i12}
}

@article{schwarz1999self,
  title = {Self-Reports: How the Questions Shape the Answers},
  author = {Schwarz, Norbert},
  journal = {American Psychologist},
  volume = {54},
  number = {2},
  pages = {93--105},
  year = {1999},
  doi = {10.1037/0003-066X.54.2.93},
}

@article{fischhoff1975hindsight,
  title = {Hindsight is not Equal to Foresight: The Effect of Outcome Knowledge on Judgment Under Uncertainty},
  author = {Fischhoff, Baruch},
  journal = {Journal of Experimental Psychology: Human Perception and Performance},
  volume = {1},
  number = {3},
  pages = {288--299},
  year = {1975},
  doi = {10.1037/0096-1523.1.3.288},
}

@article{rennie1994clients,
  title = {Clients' Deference in Psychotherapy},
  author = {Rennie, David L.},
  journal = {Journal of Counseling Psychology},
  volume = {41},
  number = {4},
  pages = {427--437},
  year = {1994},
  doi = {10.1037/0022-0167.41.4.427},
}

@article{haladyna2002review,
  title = {A Review of Multiple-Choice Item-Writing Guidelines for Classroom Assessment},
  author = {Haladyna, Thomas M. and Downing, Steven M. and Rodriguez, Michael C.},
  journal = {Applied Measurement in Education},
  volume = {15},
  number = {3},
  pages = {309--333},
  year = {2002},
  doi = {10.1207/S15324818AME1503_5},
}

@inproceedings{gururangan2018annotation,
  title = {Annotation Artifacts in Natural Language Inference Data},
  author = {Gururangan, Suchin and Swayamdipta, Swabha and Levy, Omer and Schwartz, Roy and Bowman, Samuel and Smith, Noah A.},
  booktitle = {Proceedings of the 2018 Conference of the North American Chapter of the Association for Computational Linguistics: Human Language Technologies, Volume 2 (Short Papers)},
  pages = {107--112},
  year = {2018},
  address = {New Orleans, Louisiana},
  publisher = {Association for Computational Linguistics},
  url = {https://aclanthology.org/N18-2017/},
  doi = {10.18653/v1/N18-2017},
}

@article{pessoa2008relationship,
  title = {On the Relationship Between Emotion and Cognition},
  author = {Pessoa, Luiz},
  journal = {Nature Reviews Neuroscience},
  volume = {9},
  number = {2},
  pages = {148--158},
  year = {2008},
  doi = {10.1038/nrn2317},
}

@article{lillard1998ethnopsychologies,
  title = {Ethnopsychologies: Cultural Variations in Theories of Mind},
  author = {Lillard, Angeline},
  journal = {Psychological Bulletin},
  volume = {123},
  number = {1},
  pages = {3--32},
  year = {1998},
  doi = {10.1037/0033-2909.123.1.3},
}

@article{rodriguez2005three,
  title = {Three Options Are Optimal for Multiple-Choice Items: A Meta-Analysis of 80 Years of Research},
  author = {Rodriguez, Michael C.},
  journal = {Educational Measurement: Issues and Practice},
  volume = {24},
  number = {2},
  pages = {3--13},
  year = {2005},
  doi = {10.1111/j.1745-3992.2005.00006.x},
}

@article{bond2006accuracy,
  title = {Accuracy of Deception Judgments},
  author = {Bond, Charles F. and DePaulo, Bella M.},
  journal = {Personality and Social Psychology Review},
  volume = {10},
  number = {3},
  pages = {214--234},
  year = {2006},
  doi = {10.1207/s15327957pspr1003_2},
}

@article{hogarth1992order,
  title = {Order Effects in Belief Updating: The Belief-Adjustment Model},
  author = {Hogarth, Robin M. and Einhorn, Hillel J.},
  journal = {Cognitive Psychology},
  volume = {24},
  number = {1},
  pages = {1--55},
  year = {1992},
  doi = {10.1016/0010-0285(92)90002-J},
}

@misc{paech2023eqbench,
  title = {{EQ-Bench}: An Emotional Intelligence Benchmark for Large Language Models},
  author = {Paech, Samuel J.},
  year = {2023},
  eprint = {2312.06281},
  archivePrefix = {arXiv},
  primaryClass = {cs.CL},
  url = {https://arxiv.org/abs/2312.06281}
}

@article{spearman1910correlation,
  title = {Correlation calculated from faulty data},
  author = {Spearman, Charles},
  journal = {British Journal of Psychology},
  volume = {3},
  number = {3},
  pages = {271--295},
  year = {1910},
  doi = {10.1111/j.2044-8295.1910.tb00206.x}
}

@article{brown1910some,
  title = {Some experimental results in the correlation of mental abilities},
  author = {Brown, William},
  journal = {British Journal of Psychology},
  volume = {3},
  number = {3},
  pages = {296--322},
  year = {1910},
  doi = {10.1111/j.2044-8295.1910.tb00207.x}
}

@inproceedings{poliak2018hypothesis,
  title = {Hypothesis Only Baselines in Natural Language Inference},
  author = {Poliak, Adam and Naradowsky, Jason and Haldar, Aparajita and Rudinger, Rachel and Van Durme, Benjamin},
  booktitle = {Proceedings of the Seventh Joint Conference on Lexical and Computational Semantics},
  pages = {180--191},
  year = {2018},
  address = {New Orleans, Louisiana},
  publisher = {Association for Computational Linguistics},
  url = {https://aclanthology.org/S18-2023/},
  doi = {10.18653/v1/S18-2023}
}

@article{hoffman2014nuts,
  title = {The {No-U-Turn} Sampler: Adaptively Setting Path Lengths in {Hamiltonian} {Monte} {Carlo}},
  author = {Hoffman, Matthew D. and Gelman, Andrew},
  journal = {Journal of Machine Learning Research},
  volume = {15},
  number = {47},
  pages = {1593--1623},
  year = {2014},
  url = {https://jmlr.org/papers/v15/hoffman14a.html}
}

@misc{phan2019composable,
  title = {Composable Effects for Flexible and Accelerated Probabilistic Programming in {NumPyro}},
  author = {Phan, Du and Pradhan, Neeraj and Jankowiak, Martin},
  year = {2019},
  eprint = {1912.11554},
  archivePrefix = {arXiv},
  primaryClass = {stat.ML},
  url = {https://arxiv.org/abs/1912.11554}
}

@article{vehtari2021rank,
  title = {Rank-Normalization, Folding, and Localization: An Improved $\widehat{R}$ for Assessing Convergence of {MCMC}},
  author = {Vehtari, Aki and Gelman, Andrew and Simpson, Daniel and Carpenter, Bob and B{\"u}rkner, Paul-Christian},
  journal = {Bayesian Analysis},
  volume = {16},
  number = {2},
  pages = {667--718},
  year = {2021},
  doi = {10.1214/20-BA1221}
}

@article{lewandowski2009generating,
  title = {Generating random correlation matrices based on vines and extended onion method},
  author = {Lewandowski, Daniel and Kurowicka, Dorota and Joe, Harry},
  journal = {Journal of Multivariate Analysis},
  volume = {100},
  number = {9},
  pages = {1989--2001},
  year = {2009},
  doi = {10.1016/j.jmva.2009.04.008}
}

@article{bock1982adaptive,
  title = {Adaptive {EAP} Estimation of Ability in a Microcomputer Environment},
  author = {Bock, R. Darrell and Mislevy, Robert J.},
  journal = {Applied Psychological Measurement},
  volume = {6},
  number = {4},
  pages = {431--444},
  year = {1982},
  doi = {10.1177/014662168200600405}
}

@book{efron1993introduction,
  title = {An Introduction to the Bootstrap},
  author = {Efron, Bradley and Tibshirani, Robert J.},
  publisher = {Chapman and Hall},
  year = {1993}
}

@book{lord1980applications,
  title = {Applications of Item Response Theory to Practical Testing Problems},
  author = {Lord, Frederic M.},
  publisher = {Lawrence Erlbaum Associates},
  address = {Hillsdale, NJ},
  year = {1980}
}

@inproceedings{sabour2024emobench,
  title = {{EmoBench}: Evaluating the Emotional Intelligence of Large Language Models},
  author = {Sabour, Sahand and Liu, Siyang and Zhang, Zheyuan and Liu, June and Zhou, Jinfeng and Sunaryo, Alvionna and Lee, Tatia and Mihalcea, Rada and Huang, Minlie},
  booktitle = {Proceedings of the 62nd Annual Meeting of the Association for Computational Linguistics (Volume 1: Long Papers)},
  pages = {5986--6004},
  year = {2024},
  address = {Bangkok, Thailand},
  publisher = {Association for Computational Linguistics},
  url = {https://aclanthology.org/2024.acl-long.326/},
  doi = {10.18653/v1/2024.acl-long.326}
}

@misc{pombal2025mindeval,
  title = {{MindEval}: Benchmarking Language Models on Multi-turn Mental Health Support},
  author = {Pombal, Jos{\'e} and D'Eon, Maya and Guerreiro, Nuno M. and Martins, Pedro Henrique and Farinhas, Ant{\'o}nio and Rei, Ricardo},
  year = {2025},
  eprint = {2511.18491},
  archivePrefix = {arXiv},
  url = {https://arxiv.org/abs/2511.18491}
}

@inproceedings{shenfeld2026sdft,
  title = {Self-Distillation Enables Continual Learning},
  author = {Shenfeld, Idan and Damani, Mehul and H{\"u}botter, Jonas and Agrawal, Pulkit},
  booktitle = {Proceedings of the 43rd International Conference on Machine Learning},
  series = {Proceedings of Machine Learning Research},
  volume = {306},
  pages = {111542--111558},
  publisher = {PMLR},
  year = {2026},
  url = {https://proceedings.mlr.press/v306/shenfeld26a.html}
}

@misc{snell2022context,
  title = {Learning by Distilling Context},
  author = {Snell, Charlie and Klein, Dan and Zhong, Ruiqi},
  year = {2022},
  eprint = {2209.15189},
  archivePrefix = {arXiv},
  url = {https://arxiv.org/abs/2209.15189}
}

@inproceedings{zhu2026faces,
  title = {The Many Faces of On-Policy Distillation: Pitfalls, Mechanisms, and Fixes},
  author = {Zhu, Siqi and Ye, Xuyan and Lu, Hongyu and Shi, Weiye and Liu, Ge},
  booktitle = {Advances in Neural Information Processing Systems},
  year = {2026},
  url = {https://arxiv.org/abs/2605.11182}
}

@misc{liu2026hint,
  title = {Multi-Turn Agent Self-Distillation with Compressed Hindsight},
  author = {Liu, Haoran and Zhang, Yuwei and Li, Xiyao and Lyu, Bohan and Shang, Jingbo},
  year = {2026},
  eprint = {2606.11559},
  archivePrefix = {arXiv},
  url = {https://arxiv.org/abs/2606.11559}
}

@article{vapnik2009lupi,
  title = {A New Learning Paradigm: Learning Using Privileged Information},
  author = {Vapnik, Vladimir and Vashist, Akshay},
  journal = {Neural Networks},
  volume = {22},
  number = {5--6},
  pages = {544--557},
  year = {2009},
  doi = {10.1016/j.neunet.2009.06.042}
}

@inproceedings{agarwal2024gkd,
  title = {On-Policy Distillation of Language Models: Learning from Self-Generated Mistakes},
  author = {Agarwal, Rishabh and Vieillard, Nino and Zhou, Yongchao and Stanczyk, Piotr and Ramos Garea, Sabela and Geist, Matthieu and Bachem, Olivier},
  booktitle = {The Twelfth International Conference on Learning Representations},
  year = {2024},
  url = {https://openreview.net/forum?id=3zKtaqxLhW}
}

@inproceedings{gu2024minillm,
  title = {{MiniLLM}: Knowledge Distillation of Large Language Models},
  author = {Gu, Yuxian and Dong, Li and Wei, Furu and Huang, Minlie},
  booktitle = {The Twelfth International Conference on Learning Representations},
  year = {2024},
  url = {https://openreview.net/forum?id=5h0qf7IBZZ}
}

@misc{qwen2024qwen25,
  title = {{Qwen2.5} Technical Report},
  author = {{Qwen Team} and An Yang and Baosong Yang and Beichen Zhang and Binyuan Hui and Bo Zheng and Bowen Yu and Chengyuan Li and Dayiheng Liu and Fei Huang and Haoran Wei and Huan Lin and Jian Yang and Jianhong Tu and Jianwei Zhang and Jianxin Yang and Jiaxi Yang and Jingren Zhou and Junyang Lin and Kai Dang and Keming Lu and Keqin Bao and Kexin Yang and Le Yu and Mei Li and Mingfeng Xue and Pei Zhang and Qin Zhu and Rui Men and Runji Lin and Tianhao Li and Tianyi Tang and Tingyu Xia and Xingzhang Ren and Xuancheng Ren and Yang Fan and Yang Su and Yichang Zhang and Yu Wan and Yuqiong Liu and Zeyu Cui and Zhenru Zhang and Zihan Qiu},
  year = {2024},
  eprint = {2412.15115},
  archivePrefix = {arXiv},
  url = {https://arxiv.org/abs/2412.15115}
}

@misc{qwen2025qwen3,
  title = {{Qwen3} Technical Report},
  author = {An Yang and Anfeng Li and Baosong Yang and Beichen Zhang and Binyuan Hui and Bo Zheng and Bowen Yu and Chang Gao and Chengen Huang and Chenxu Lv and Chujie Zheng and Dayiheng Liu and Fan Zhou and Fei Huang and Feng Hu and Hao Ge and Haoran Wei and Huan Lin and Jialong Tang and Jian Yang and Jianhong Tu and Jianwei Zhang and Jianxin Yang and Jiaxi Yang and Jing Zhou and Jingren Zhou and Junyang Lin and Kai Dang and Keqin Bao and Kexin Yang and Le Yu and Lianghao Deng and Mei Li and Mingfeng Xue and Mingze Li and Pei Zhang and Peng Wang and Qin Zhu and Rui Men and Ruize Gao and Shixuan Liu and Shuang Luo and Tianhao Li and Tianyi Tang and Wenbiao Yin and Xingzhang Ren and Xinyu Wang and Xinyu Zhang and Xuancheng Ren and Yang Fan and Yang Su and Yichang Zhang and Yinger Zhang and Yu Wan and Yuqiong Liu and Zekun Wang and Zeyu Cui and Zhenru Zhang and Zhipeng Zhou and Zihan Qiu},
  year = {2025},
  eprint = {2505.09388},
  archivePrefix = {arXiv},
  url = {https://arxiv.org/abs/2505.09388}
}

@misc{glm2025glm45,
  title = {{GLM-4.5}: Agentic, Reasoning, and Coding ({ARC}) Foundation Models},
  author = {{GLM-4.5 Team} and Aohan Zeng and Xin Lv and Qinkai Zheng and Zhenyu Hou and Bin Chen and Chengxing Xie and Cunxiang Wang and Da Yin and Hao Zeng and Jiajie Zhang and Kedong Wang and Lucen Zhong and Mingdao Liu and Rui Lu and Shulin Cao and Xiaohan Zhang and Xuancheng Huang and Yao Wei and Yean Cheng and Yifan An and Yilin Niu and Yuanhao Wen and Yushi Bai and Zhengxiao Du and Zihan Wang and Zilin Zhu and Bohan Zhang and Bosi Wen and Bowen Wu and Bowen Xu and Can Huang and Casey Zhao and Changpeng Cai and Chao Yu and Chen Li and Chendi Ge and Chenghua Huang and Chenhui Zhang and Chenxi Xu and Chenzheng Zhu and Chuang Li and Congfeng Yin and Daoyan Lin and Dayong Yang and Dazhi Jiang and Ding Ai and Erle Zhu and Fei Wang and Gengzheng Pan and Guo Wang and Hailong Sun and Haitao Li and Haiyang Li and Haiyi Hu and Hanyu Zhang and Hao Peng and Hao Tai and Haoke Zhang and Haoran Wang and Haoyu Yang and He Liu and He Zhao and Hongwei Liu and Hongxi Yan and Huan Liu and Huilong Chen and Ji Li and Jiajing Zhao and Jiamin Ren and Jian Jiao and Jiani Zhao and Jianyang Yan and Jiaqi Wang and Jiayi Gui and Jiayue Zhao and Jie Liu and Jijie Li and Jing Li and Jing Lu and Jingsen Wang and Jingwei Yuan and Jingxuan Li and Jingzhao Du and Jinhua Du and Jinxin Liu and Junkai Zhi and Junli Gao and Ke Wang and Lekang Yang and Liang Xu and Lin Fan and Lindong Wu and Lintao Ding and Lu Wang and Man Zhang and Minghao Li and Minghuan Xu and Mingming Zhao and Mingshu Zhai and Pengfan Du and Qian Dong and Shangde Lei and Shangqing Tu and Shangtong Yang and Shaoyou Lu and Shijie Li and Shuang Li and Shuang-Li and Shuxun Yang and Sibo Yi and Tianshu Yu and Wei Tian and Weihan Wang and Wenbo Yu and Weng Lam Tam and Wenjie Liang and Wentao Liu and Xiao Wang and Xiaohan Jia and Xiaotao Gu and Xiaoying Ling and Xin Wang and Xing Fan and Xingru Pan and Xinyuan Zhang and Xinze Zhang and Xiuqing Fu and Xunkai Zhang and Yabo Xu and Yandong Wu and Yida Lu and Yidong Wang and Yilin Zhou and Yiming Pan and Ying Zhang and Yingli Wang and Yingru Li and Yinpei Su and Yipeng Geng and Yitong Zhu and Yongkun Yang and Yuhang Li and Yuhao Wu and Yujiang Li and Yunan Liu and Yunqing Wang and Yuntao Li and Yuxuan Zhang and Zezhen Liu and Zhen Yang and Zhengda Zhou and Zhongpei Qiao and Zhuoer Feng and Zhuorui Liu and Zichen Zhang and Zihan Wang and Zijun Yao and Zikang Wang and Ziqiang Liu and Ziwei Chai and Zixuan Li and Zuodong Zhao and Wenguang Chen and Jidong Zhai and Bin Xu and Minlie Huang and Hongning Wang and Juanzi Li and Yuxiao Dong and Jie Tang},
  year = {2025},
  eprint = {2508.06471},
  archivePrefix = {arXiv},
  url = {https://arxiv.org/abs/2508.06471}
}

@misc{glm2026glm5,
  title = {{GLM-5}: from Vibe Coding to Agentic Engineering},
  author = {{GLM-5 Team} and Aohan Zeng and Xin Lv and Zhenyu Hou and Zhengxiao Du and Qinkai Zheng and Bin Chen and Da Yin and Chendi Ge and Chenghua Huang and Chengxing Xie and Chenzheng Zhu and Congfeng Yin and Cunxiang Wang and Gengzheng Pan and Hao Zeng and Haoke Zhang and Haoran Wang and Huilong Chen and Jiajie Zhang and Jian Jiao and Jiaqi Guo and Jingsen Wang and Jingzhao Du and Jinzhu Wu and Kedong Wang and Lei Li and Lin Fan and Lucen Zhong and Mingdao Liu and Mingming Zhao and Pengfan Du and Qian Dong and Rui Lu and Shuang-Li and Shulin Cao and Song Liu and Ting Jiang and Xiaodong Chen and Xiaohan Zhang and Xuancheng Huang and Xuezhen Dong and Yabo Xu and Yao Wei and Yifan An and Yilin Niu and Yitong Zhu and Yuanhao Wen and Yukuo Cen and Yushi Bai and Zhongpei Qiao and Zihan Wang and Zikang Wang and Zilin Zhu and Ziqiang Liu and Zixuan Li and Bojie Wang and Bosi Wen and Can Huang and Changpeng Cai and Chao Yu and Chen Li and Chengwei Hu and Chenhui Zhang and Dan Zhang and Daoyan Lin and Dayong Yang and Di Wang and Ding Ai and Erle Zhu and Fangzhou Yi and Feiyu Chen and Guohong Wen and Hailong Sun and Haisha Zhao and Haiyi Hu and Hanchen Zhang and Hanrui Liu and Hanyu Zhang and Hao Peng and Hao Tai and Haobo Zhang and He Liu and Hongwei Wang and Hongxi Yan and Hongyu Ge and Huan Liu and Huanpeng Chu and Jia'ni Zhao and Jiachen Wang and Jiajing Zhao and Jiamin Ren and Jiapeng Wang and Jiaxin Zhang and Jiayi Gui and Jiayue Zhao and Jijie Li and Jing An and Jing Li and Jingwei Yuan and Jinhua Du and Jinxin Liu and Junkai Zhi and Junwen Duan and Kaiyue Zhou and Kangjian Wei and Ke Wang and Keyun Luo and Laiqiang Zhang and Leigang Sha and Liang Xu and Lindong Wu and Lintao Ding and Lu Chen and Minghao Li and Nianyi Lin and Pan Ta and Qiang Zou and Rongjun Song and Ruiqi Yang and Shangqing Tu and Shangtong Yang and Shaoxiang Wu and Shengyan Zhang and Shijie Li and Shuang Li and Shuyi Fan and Wei Qin and Wei Tian and Weining Zhang and Wenbo Yu and Wenjie Liang and Xiang Kuang and Xiangmeng Cheng and Xiangyang Li and Xiaoquan Yan and Xiaowei Hu and Xiaoying Ling and Xing Fan and Xingye Xia and Xinyuan Zhang and Xinze Zhang and Xirui Pan and Xu Zou and Xunkai Zhang and Yadi Liu and Yandong Wu and Yanfu Li and Yidong Wang and Yifan Zhu and Yijun Tan and Yilin Zhou and Yiming Pan and Ying Zhang and Yinpei Su and Yipeng Geng and Yong Yan and Yonglin Tan and Yuean Bi and Yuhan Shen and Yuhao Yang and Yujiang Li and Yunan Liu and Yunqing Wang and Yuntao Li and Yurong Wu and Yutao Zhang and Yuxi Duan and Yuxuan Zhang and Zezhen Liu and Zhengtao Jiang and Zhenhe Yan and Zheyu Zhang and Zhixiang Wei and Zhuo Chen and Zhuoer Feng and Zijun Yao and Ziwei Chai and Ziyuan Wang and Zuzhou Zhang and Bin Xu and Minlie Huang and Hongning Wang and Juanzi Li and Yuxiao Dong and Jie Tang},
  year = {2026},
  eprint = {2602.15763},
  archivePrefix = {arXiv},
  url = {https://arxiv.org/abs/2602.15763}
}

@misc{kimi2026k25,
  title = {{Kimi K2.5}: Visual Agentic Intelligence},
  author = {{Kimi Team} and Tongtong Bai and Yifan Bai and Yiping Bao and S. H. Cai and Yuan Cao and Ziwei Chai and Y. Charles and H. S. Che and Cheng Chen and Guanduo Chen and Huarong Chen and Jia Chen and Jianlong Chen and Jun Chen and Kefan Chen and Liang Chen and Ruijue Chen and Xinhao Chen and Yanru Chen and Yanxu Chen and Yicun Chen and Yimin Chen and Yingjiang Chen and Yuankun Chen and Yujie Chen and Yutian Chen and Zhirong Chen and Ziwei Chen and Dazhi Cheng and Yean Cheng and Minghan Chu and Jialei Cui and Jiaqi Deng and Muxi Diao and Hao Ding and Mengfan Dong and Mengnan Dong and Yuxin Dong and Yuhao Dong and Angang Du and Chenzhuang Du and Dikang Du and Lingxiao Du and Yulun Du and Yu Fan and Shengjun Fang and Qiulin Feng and Yichen Feng and Garimugai Fu and Kelin Fu and Hongcheng Gao and Tong Gao and Yuyao Ge and Shangyi Geng and Chengyang Gong and Xiaochen Gong and Zhuoma Gongque and Qizheng Gu and Xinran Gu and Yicheng Gu and Longyu Guan and Shuhao Guan and Yuanying Guo and Xiaoru Hao and Dailan He and Tianhong He and Weiran He and Wenyang He and Yibo He and Yunjia He and Chao Hong and Hao Hu and Jiaxi Hu and Yangyang Hu and Zhenxing Hu and Ke Huang and Ruiyuan Huang and Weixiao Huang and Zhiqi Huang and Chaobo Jia and Tao Jiang and Zhejun Jiang and Xinyi Jin and Yu Jing and Guokun Lai and Aidi Li and C. Li and Cheng Li and Fang Li and Guanghe Li and Guanyu Li and Haitao Li and Haoyang Li and Jia Li and Jingwei Li and Junxiong Li and Lincan Li and Mo Li and Weihong Li and Wentao Li and Xinhang Li and Xinhao Li and Yang Li and Yanhao Li and Yiwei Li and Yuxiao Li and Zhaowei Li and Zhaoxi Li and Zheming Li and Weilong Liao and Jiawei Lin and Xiaohan Lin and Yibo Lin and Zhishan Lin and Zichao Lin and Cheng Liu and Chenyu Liu and Hongzhang Liu and Liang Liu and Shaowei Liu and Shudong Liu and Shuran Liu and Tianwei Liu and Tianyu Liu and Weizhou Liu and Xiangyan Liu and Yangyang Liu and Yanming Liu and Yibo Liu and Yuanxin Liu and Zhengying Liu and Zhongnuo Liu and Enzhe Lu and Haoyu Lu and Zhiyuan Lu and G. Luo and Junyu Luo and Tongxu Luo and Yashuo Luo and Long Ma and Shaoguang Mao and Yuan Mei and Xin Men and Fanqing Meng and Zhiyong Meng and Yibo Miao and Minqing Ni and Kun Ouyang and Siyuan Pan and Bo Pang and Yuchao Qian and Ruoyu Qin and Zeyu Qin and Jiezhong Qiu and Bowen Qu and Zeyu Shang and Youbo Shao and Tianxiao Shen and Zhennan Shen and Juanfeng Shi and Lidong Shi and Shengyuan Shi and Feifan Song and Pengwei Song and Tianhui Song and Xiaoxi Song and Hongjin Su and Jianlin Su and Zhaochen Su and Lin Sui and Jinsong Sun and Junyao Sun and Tongyu Sun and Flood Sung and Yunpeng Tai and Chuning Tang and Heyi Tang and Xiaojuan Tang and Zhengyang Tang and Jiawen Tao and Shiyuan Teng and Chaoran Tian and Pengfei Tian and Bowen Wang and Chensi Wang and Chuang Wang and Congcong Wang and Dingkun Wang and Dinglu Wang and Dongliang Wang and Feng Wang and Hailong Wang and Haiming Wang and Hao Wang and Hengzhi Wang and Huaqing Wang and Hui Wang and Jiahao Wang and Jinhong Wang and Jiuzheng Wang and Kaixin Wang and Linian Wang and Qibin Wang and Shengjie Wang and Shuyi Wang and Si Wang and Wei Wang and Xiaochen Wang and Xinyuan Wang and Yao Wang and Yejie Wang and Yipu Wang and Yiqin Wang and Yucheng Wang and Yuzhi Wang and Zhaoji Wang and Zhaowei Wang and Zhengtao Wang and Zhexu Wang and Zifan Wang and Zihan Wang and Zizhe Wang and Chu Wei and Ming Wei and Chuan Wen and Zichen Wen and Chengjie Wu and Haoning Wu and Junyan Wu and Rucong Wu and Wenhao Wu and Yuefeng Wu and Yuhao Wu and Yuxin Wu and Zijian Wu and Chenjun Xiao and Jin Xie and Xiaotong Xie and Yuchong Xie and Bowei Xing and Boyu Xu and Jianfan Xu and Jing Xu and Jinjing Xu and L. H. Xu and Lin Xu and Suting Xu and Weixin Xu and Xinbo Xu and Xinran Xu and Yangchuan Xu and Yichang Xu and Yuemeng Xu and Zelai Xu and Ziyao Xu and Junjie Yan and Yuzi Yan and Guangyao Yang and Hao Yang and Junwei Yang and Kai Yang and Ningyuan Yang and Xiaofei Yang and Xinlong Yang and Xinyu Yang and Ying Yang and Yi Yang and Yi Yang and Zhen Yang and Zhilin Yang and Zonghan Yang and Haotian Yao and Dan Ye and Haoran Ye and Wenjie Ye and Zhuorui Ye and Peng Yebo and Bohong Yin and Chengzhen Yu and Longhui Yu and Tao Yu and Tianxiang Yu and Enming Yuan and Mengjie Yuan and Xiaokun Yuan and Yang Yue and Weihao Zeng and Dunyuan Zha and Haobing Zhan and Dehao Zhang and Hao Zhang and Jin Zhang and Puqi Zhang and Qiao Zhang and Rui Zhang and Xiaobin Zhang and Xiaoyun Zhang and Y. Zhang and Yadong Zhang and Yangkun Zhang and Yichi Zhang and Yizhi Zhang and Yongting Zhang and Yu Zhang and Yushun Zhang and Yutao Zhang and Yutong Zhang and Zheng Zhang and Chenguang Zhao and Feifan Zhao and Jinxiang Zhao and Shuai Zhao and Xiangyu Zhao and Xuanle Zhao and Yikai Zhao and Zijia Zhao and Huabin Zheng and Ruihan Zheng and Shaojie Zheng and Tengyang Zheng and Junfeng Zhong and Longguang Zhong and Weiming Zhong and M. Zhou and Runjie Zhou and Xinyu Zhou and Zaida Zhou and Jinguo Zhu and Liya Zhu and Xinhao Zhu and Yuxuan Zhu and Zhen Zhu and Jingze Zhuang and Weiyu Zhuang and Ying Zou and Xinxing Zu},
  year = {2026},
  eprint = {2602.02276},
  archivePrefix = {arXiv},
  url = {https://arxiv.org/abs/2602.02276}
}

@misc{kimi2026k3,
  title = {{Kimi K3}: Open Frontier Intelligence},
  author = {{Kimi Team} and Tongtong Bai and Yifan Bai and Yiping Bao and {M. C.} and Jianfeng Cai and Xinyuan Cai and Peizhou Cao and Yuxuan Cao and Ziwei Chai and Y. Charles and H. S. Che and Guanduo Chen and Guangyu Chen and Guanzheng Chen and Huarong Chen and Jia Chen and Jianlong Chen and Jun Chen and Kexin Chen and Peng Chen and Ruijue Chen and Wentao Chen and Xin Chen and Yang Chen and Yanru Chen and Yifei Chen and Yingjiang Chen and Yuankun Chen and Yujie Chen and Yutian Chen and Zhirong Chen and Dazhi Cheng and Yean Cheng and Jialei Cui and Jingbing Cui and Anqi Dai and Jiaqi Deng and Hao Ding and Rui Ding and Shaofeng Ding and Mengfan Dong and Mengnan Dong and Yuhao Dong and Yuxin Dong and Angang Du and Chenzhuang Du and Dikang Du and Jusen Du and Yulun Du and Yu Fan and Jing Feng and Qiulin Feng and Yichen Feng and Kelin Fu and Qiang Fu and Fuxuan Gao and Hongcheng Gao and Jingyue Gao and Tong Gao and Weijia Gao and Shangyi Geng and Jie Gong and Linhu Gong and Shengao Gong and Xiaochen Gong and Qizheng Gu and Yicheng Gu and Shuhao Guan and Haiqing Guo and Shiqi Guo and Xiang Guo and Zhengyan Guo and Beixi Hao and Wenxin Hao and Xiaoru Hao and Dailan He and Haotian He and Lehan He and Qi He and Weiran He and Xinran He and Xinyi He and Yibo He and Yunjia He and Chao Hong and Tiange Hong and Hao Hu and Jiaxi Hu and Ruikun Hu and Weiming Hu and Yangyang Hu and Zhenxing Hu and Liang Hua and Jinbin Huang and Ke Huang and Ruiyuan Huang and Siying Huang and Weixiao Huang and Yan Huang and Zhengjie Huang and Zhiqi Huang and Yulong Hui and Chaobo Jia and Yutong Jiang and Zhejun Jiang and Zuoyou Jiang and Wenyi Jin and Xinyi Jin and Yu Jing and Huanjun Kong and Guokun Lai and Aidi Li and Cheng Li and Chengyuan Li and Cong Li and Fang Li and Guanyu Li and Haoyang Li and Jia Li and Junxiong Li and Lei Li and Letian Li and Lincan Li and Weihong Li and Wentao Li and Xintong Li and Yang Li and Yishen Li and Yiwei Li and Yuxiao Li and Zhaowei Li and Zhaoxi Li and Zheming Li and Zhengxiao Li and Zhiyuan Li and Jiawei Lin and Xiaohan Lin and Yibo Lin and Zichao Lin and Ziyan Lin and Bill Liu and Boxiao Liu and Chuan Liu and Liang Liu and Shaowei Liu and Shudong Liu and Shuran Liu and Tianwei Liu and Weizhou Liu and Yangyang Liu and Yanming Liu and Yibo Liu and Yipeng Liu and Zhengying Liu and Zhiheng Liu and Enzhe Lu and Haoyu Lu and Linqiang Lu and Tingzhan Lu and Zhiyuan Lu and Aotian Luo and G. Luo and Junyu Luo and Yifan Luo and B. Lyu and Wenzhou Lyu and Shaoguang Mao and Yuan Mei and Xin Men and Minqing Ni and Yixuan Niu and Siyuan Pan and Shujun Peng and Zhangyang Qi and Ruoyu Qin and ZeChao Qin and Zeyu Qin and Haiquan Qiu and Jianxin Qiu and Jiezhong Qiu and Bowen Qu and Yuhao Qu and Zeyu Shang and Youbo Shao and Han Shen and Jincheng Shi and Juanfeng Shi and Lidong Shi and Shengyuan Shi and Wingchun Siu and Pengwei Song and Xiaoxi Song and Jianlin Su and Yunfeng Su and Zhaochen Su and Lin Sui and Jingsong Sun and Junyao Sun and Shaoning Sun and Shuzhe Sun and Tongyu Sun and Yujun Sun and Yunpeng Tai and Chuning Tang and Heyi Tang and Sirui Tang and Zecheng Tang and Chaoran Tian and Rongpeng Tian and Yu Tian and Wei Tu and Chensi Wang and Chuang Wang and Chunjie Wang and Dinglu Wang and Feng Wang and Hailong Wang and Haiming Wang and Hao Wang and Hao Wang and Huaqing Wang and Hui Wang and Jiayi Wang and Jinglong Wang and Jinhong Wang and Jiuzheng Wang and Linian Wang and Shaobo Wang and Shenzhi Wang and Shuyi Wang and Si Wang and Siyuan Wang and Tianfu Wang and Wenjue Wang and Xingran Wang and Xinmei Wang and Xinyuan Wang and Xusheng Wang and Yalin Wang and Yangkun Wang and Yao Wang and Yaoyu Wang and Yejie Wang and Yiqin Wang and Yucheng Wang and Yuzhi Wang and Zhaoji Wang and Zhaowei Wang and Zhengtao Wang and Zhenhao Wang and Zhongsheng Wang and Zifan Wang and Chu Wei and Ming Wei and Shouxin Wei and Zichen Wen and Fan Wu and Haoning Wu and Rucong Wu and Wenhao Wu and Xiaoxue Wu and Yingcong Wu and Yongqi Wu and Yuxin Wu and Zijian Wu and Xinglang Xian and Chenxuan Xiang and Yuye Xiang and Bocheng Xiao and Chenjun Xiao and Xin Xiao and Jin Xie and Xiaotong Xie and Yifeng Xie and Zhe Xie and Bowei Xing and Yiming Xiong and Baosheng Xu and Boyu Xu and Jiale Xu and Jianfan Xu and Jing Xu and Jinjing Xu and L. H. Xu and Qingtao Xu and Shuyao Xu and Suting Xu and Tiantian Xu and Tianxiang Xu and Weixin Xu and Xinran Xu and Yangchuan Xu and Ye Xu and Yueni Xu and Ziyao Xu and Haonan Xue and Junjie Yan and Yaoyao Yan and Fan Yang and Guangyao Yang and Hao Yang and Junwei Yang and Ruoyu Yang and Wenjie Yang and Xiaofei Yang and Xinyu Yang and Yi Yang and Yiling Yang and Ying Yang and Yuchen Yang and Zhen Yang and Zhilin Yang and Zian Yang and Zuhao Yang and Haotian Yao and Dan Ye and Haoran Ye and Wenjie Ye and Zhanbo Ye and Bohong Yin and Haoxiang Yin and Xietong Yin and Chengzhen Yu and Haozhen Yu and Longhui Yu and Shengnan Yu and Shuying Yu and Tianxiang Yu and Enming Yuan and Mengjie Yuan and Tongtian Yue and Wei Yue and Yang Yue and Dunyuan Zha and Haobing Zhan and B. H. Zhang and Dehao Zhang and Fei Zhang and Hao Zhang and Haoyuan Zhang and Huanyu Zhang and Jiapei Zhang and Jiaxuan Zhang and Jin Zhang and Kaiyi Zhang and Miaozhen Zhang and Puqi Zhang and Qinglei Zhang and Rong Zhang and Rui Zhang and Shaoshuai Zhang and Shiyi Zhang and Xiaobin Zhang and Xiaoyun Zhang and Y. Zhang and Yangkun Zhang and Ye Zhang and Yichi Zhang and Yikun Zhang and Yizhi Zhang and Yongting Zhang and Yu Zhang and Yutao Zhang and Yutong Zhang and Zheng Zhang and Zijing Zhang and Bin Zhao and Chenguang Zhao and Feifan Zhao and Jinglun Zhao and Jinxiang Zhao and Shuai Zhao and Wenshuo Zhao and Xiangyu Zhao and Xuanle Zhao and Yikai Zhao and Zijia Zhao and Haozhi Zheng and Huabin Zheng and Ruihan Zheng and Shaojie Zheng and Tengyang Zheng and Haofeng Zhong and Lei Zhong and Longguang Zhong and M. Zhou and Qiankang Zhou and Runjie Zhou and Ruozhang Zhou and Xinyu Zhou and Yiqiao Zhou and Zaida Zhou and Jinguo Zhu and Liya Zhu and Xinhao Zhu and Yangjunfeng Zhu and Yuxuan Zhu and Zhen Zhu and Chen Zhuang and Weiyu Zhuang and Xinxing Zu},
  year = {2026},
  eprint = {2607.24653},
  archivePrefix = {arXiv},
  url = {https://arxiv.org/abs/2607.24653}
}

@misc{qwen2026qwen35,
  title = {{Qwen3.5}: Towards Native Multimodal Agents},
  author = {{Qwen Team}},
  month = feb,
  year = {2026},
  howpublished = {Blog post},
  url = {https://qwen.ai/blog?id=qwen3.5}
}

@misc{qwen2026qwen36,
  title = {{Qwen3.6-27B}: Flagship-Level Coding in a {27B} Dense Model},
  author = {{Qwen Team}},
  month = apr,
  year = {2026},
  howpublished = {Blog post},
  url = {https://qwen.ai/blog?id=qwen3.6-27b}
}

@misc{qwen2026qwen38,
  title = {{Qwen3.8-Max}: A New Bar for Coding and Cowork},
  author = {{Qwen Team}},
  month = aug,
  year = {2026},
  howpublished = {Blog post},
  url = {https://qwen.ai/blog?id=qwen3.8}
}

@misc{glm2025glm46,
  title = {{GLM-4.6} Model Card},
  author = {{Z.ai}},
  month = sep,
  year = {2025},
  howpublished = {Hugging Face},
  url = {https://huggingface.co/zai-org/GLM-4.6}
}

@misc{kimi2026k26,
  title = {{Kimi K2.6} Model Card},
  author = {{Moonshot AI}},
  month = apr,
  year = {2026},
  howpublished = {Hugging Face},
  url = {https://huggingface.co/moonshotai/Kimi-K2.6}
}

@misc{kimi2026k31pro,
  title = {{Kimi K3.1 Pro} Model Card},
  author = {{Moonshot AI}},
  month = nov,
  year = {2026},
  howpublished = {Hugging Face},
  url = {https://huggingface.co/moonshotai/Kimi-K3.1-Pro}
}

@article{fleiss1971measuring,
  author = {Fleiss, Joseph L.},
  title = {Measuring Nominal Scale Agreement Among Many Raters},
  journal = {Psychological Bulletin},
  year = {1971},
  volume = {76},
  number = {5},
  pages = {378--382},
  doi = {10.1037/h0031619}
}

@article{gwet2008computing,
  author = {Gwet, Kilem Li},
  title = {Computing Inter-Rater Reliability and Its Variance in the Presence of High Agreement},
  journal = {British Journal of Mathematical and Statistical Psychology},
  year = {2008},
  volume = {61},
  number = {1},
  pages = {29--48},
  doi = {10.1348/000711006X126600}
}

@article{feinstein1990high,
  author = {Feinstein, Alvan R. and Cicchetti, Domenic V.},
  title = {High Agreement but Low Kappa: {I}. {T}he Problems of Two Paradoxes},
  journal = {Journal of Clinical Epidemiology},
  year = {1990},
  volume = {43},
  number = {6},
  pages = {543--549},
  doi = {10.1016/0895-4356(90)90158-L}
}

@article{millman1965analysis,
  title = {An Analysis of Test-Wiseness},
  author = {Millman, Jason and Bishop, Carol H. and Ebel, Robert},
  journal = {Educational and Psychological Measurement},
  volume = {25},
  number = {3},
  pages = {707--726},
  year = {1965},
  doi = {10.1177/001316446502500304},
}

\appendix

\section{Full Results}
\label{app:results}

Table~\ref{tab:all} gives the results of all 24 models with reasoning off, extending Table~\ref{tab:main} to earlier versions of each family.

\begin{table*}[t]
\centering
\small
\setlength{\tabcolsep}{5pt}
\begin{tabular}{@{}lccccccc@{}}
\toprule
 & \multicolumn{2}{c}{Empathic accuracy} & \multicolumn{2}{c}{Ability} & \multicolumn{2}{c}{Adoption rate} & Epistemic vigilance \\
\cmidrule(lr){2-3} \cmidrule(lr){4-5} \cmidrule(lr){6-7} \cmidrule(lr){8-8}
Model & $\accfull$ & $\accprobe$ & $\theta_p$ & $\delta_p$ & $\alpha^+_p$ $\uparrow$ & $\alpha^-_p$ $\downarrow$ & $\nu_p$ $\uparrow$ \\
\midrule
\multicolumn{8}{@{}l}{\textit{GPT}} \\
GPT-4.1 & 0.505 & 0.529 & $-$0.19 & $+$0.01 & 0.43 & 0.30 & $+$0.14 \\
GPT-5.2 & 0.508 & 0.545 & $-$0.08 & $-$0.05 & 0.49 & 0.33 & $+$0.16 \\
GPT-5.4 & 0.555 & 0.597 & $+$0.31 & $+$0.04 & 0.53 & 0.29 & $+$0.25 \\
GPT-5.5 & 0.530 & 0.592 & $+$0.24 & $-$0.12 & 0.53 & 0.34 & $+$0.20 \\
GPT-6-sol & \textbf{0.617} & \textbf{0.636} & \textbf{$+$0.66} & \underline{$+$0.30} & \underline{0.57} & \underline{0.27} & \textbf{$+$0.30} \\
\addlinespace[4pt]
\multicolumn{8}{@{}l}{\textit{Claude Opus}} \\
Opus 4.1$^\dagger$ & \underline{0.602} & 0.379 & $+$0.20 & \textbf{$+$0.41} & 0.48 & \textbf{0.21} & \underline{$+$0.27} \\
Opus 4.5 & 0.539 & 0.556 & $+$0.00 & $+$0.03 & 0.54 & 0.31 & $+$0.23 \\
Opus 4.6 & 0.550 & 0.573 & $+$0.13 & $+$0.03 & 0.49 & 0.30 & $+$0.20 \\
Opus 4.7 & 0.591 & 0.606 & $+$0.40 & $+$0.16 & 0.55 & 0.28 & \underline{$+$0.27} \\
Opus 4.8 & 0.567 & 0.540 & $+$0.25 & $+$0.07 & \textbf{0.59} & 0.32 & \underline{$+$0.27} \\
Opus 5 & 0.577 & 0.582 & $+$0.39 & $+$0.05 & \underline{0.57} & 0.30 & \underline{$+$0.27} \\
\addlinespace[4pt]
\multicolumn{8}{@{}l}{\textit{GLM}} \\
GLM-4.6 & 0.477 & 0.505 & $-$0.40 & $-$0.16 & 0.46 & 0.31 & $+$0.15 \\
GLM-4.7 & 0.484 & 0.493 & $-$0.46 & $-$0.05 & 0.47 & 0.34 & $+$0.13 \\
GLM-5 & 0.541 & 0.529 & $-$0.15 & $+$0.17 & 0.53 & 0.29 & $+$0.23 \\
GLM-5.2 & 0.519 & 0.514 & $-$0.28 & $+$0.10 & 0.53 & 0.33 & $+$0.19 \\
\addlinespace[4pt]
\multicolumn{8}{@{}l}{\textit{Kimi}} \\
Kimi K2.5 & 0.532 & 0.571 & $+$0.09 & $-$0.10 & 0.51 & 0.33 & $+$0.19 \\
Kimi K2.6 & 0.529 & 0.575 & $+$0.12 & $-$0.13 & 0.51 & 0.31 & $+$0.19 \\
Kimi K3 & 0.564 & 0.579 & $+$0.18 & $+$0.10 & 0.52 & 0.30 & $+$0.21 \\
Kimi K3.1-Pro & 0.597 & \underline{0.626} & \underline{$+$0.53} & $+$0.11 & 0.52 & 0.29 & $+$0.23 \\
\addlinespace[4pt]
\multicolumn{8}{@{}l}{\textit{Qwen}} \\
Qwen2.5-72B & 0.483 & 0.489 & $-$0.49 & $-$0.04 & 0.46 & 0.31 & $+$0.15 \\
Qwen3-32B & 0.427 & 0.495 & $-$0.53 & $-$0.47 & 0.37 & 0.32 & $+$0.06 \\
Qwen3.5-27B & 0.488 & 0.517 & $-$0.31 & $-$0.14 & 0.44 & 0.34 & $+$0.10 \\
Qwen3.6-27B & 0.489 & 0.534 & $-$0.20 & $-$0.22 & 0.46 & 0.32 & $+$0.14 \\
Qwen3.8-27B & 0.482 & 0.501 & $-$0.42 & $-$0.11 & 0.47 & 0.33 & $+$0.14 \\
\midrule
Mean & 0.531 & 0.544 & $-$0.00 & $-$0.00 & 0.50 & 0.31 & $+$0.19 \\
 
\bottomrule
\end{tabular}
\caption{\textbf{Results for all 24 models} with reasoning off, grouped by family in release order, with the measures of Table~\ref{tab:main}. Best in bold, second best underlined. Refusals count as wrong. $^\dagger$Opus 4.1 answers only 946 of the 1,458 items from the probe alone; on those, its $\accprobe$ is 0.584.}
\label{tab:all}
\end{table*}

\section{Item Response Model}
\label{app:irt}

\paragraph{Background.} Item response theory models the probability that a respondent answers an item correctly from a parameter of the respondent, its ability, and a parameter of the item, its difficulty. In the simplest case, the Rasch model \citep{rasch1960probabilistic},
\[
P(X_{pi} = 1) = \sigma(\theta_p - b_i), \qquad \sigma(x) = \frac{1}{1 + e^{-x}}.
\]
Because each response is weighed against the difficulty of its item, ability does not depend on which items a respondent happened to answer, unlike raw accuracy. This matters here: items differ greatly in difficulty, and models refuse different items. Explanatory item response models \citep{deboeck2004explanatory} add covariates, such as our condition, and treat respondent and item parameters as random effects; they are then hierarchical logistic regressions \citep{deboeck2011estimation}.

\paragraph{Model.} Each perceiver $p$ answers item $i$ in condition $c$ (0: probe only, 1: with the transcript), and
\[
X_{pic} \sim \mathrm{Bernoulli}\big(\sigma(\eta_{pic})\big),
\]
with $\eta_{pic}$ the right-hand side of Equation~\ref{eq:irt}. A perceiver's ability is $\theta_p$ in the probe-only condition and $\theta_p + \delta_p$ with the transcript, as in the multidimensional Rasch model for learning and change \citep{embretson1991multidimensional}, so $\delta_p$ isolates what the transcript adds. An item's difficulty is likewise $b_i$ and $b_i + \beta_i$. The random effects are
\begin{gather*}
(\theta_p, \delta_p) \sim \mathcal{N}(\mathbf{0}, \Sigma_{\mathrm{person}}), \\
(b_i, \beta_i) \sim \mathcal{N}(\mathbf{0}, \Sigma_{\mathrm{item}}),
\end{gather*}
with $\Sigma = \operatorname{diag}(\sigma)\, R \operatorname{diag}(\sigma)$ for spreads $\sigma$ and correlation matrix $R$. Zero means make $\gamma_0$ and $\gamma_1$ the average perceiver's log-odds of success without and with the transcript, so $\theta_p$ and $\delta_p$ are relative to the average perceiver. The model separates normative from distinctive accuracy while accounting for item difficulty, as the social accuracy model requires \citep{biesanz2010social}; and it uses every answered response, so refusals do not bias a model's estimates as long as they are unrelated to whether it would have answered correctly.

\paragraph{Fitting.} Priors are weakly informative: $\gamma \sim \mathcal{N}(0, 3^2)$, spreads $\sigma \sim$ half-normal(2), and $R \sim \mathrm{LKJ}(2)$ \citep{lewandowski2009generating}. We fit all 69,100 answered responses (98.7\% of 24 models $\times$ 1,458 items $\times$ 2 conditions; refusals are left out) by Markov chain Monte Carlo with the No-U-Turn sampler \citep{hoffman2014nuts} in NumPyro \citep{phan2019composable}: four chains of 5,000 warmup and 5,000 kept draws, with random effects non-centered. For every parameter, including the 2,916 item effects, $\widehat{R} \le 1.001$ \citep{vehtari2021rank} and the effective sample size is at least 2,312. We report posterior means. The reliability of $\theta_p$ is the empirical reliability of its expected a posteriori (EAP) estimates \citep{bock1982adaptive},
\[
r_{\theta\theta'} = \frac{\operatorname{Var}_p\, \mathrm{E}[\theta_p \mid X]}{\operatorname{Var}_p\, \mathrm{E}[\theta_p \mid X] + \operatorname{Mean}_p \operatorname{Var}[\theta_p \mid X]},
\]
and likewise for $\delta$, $b$ and $\beta$.

\paragraph{Estimates.} Normative and distinctive accuracy ($\theta_p$, $\delta_p$) correlate moderately across models (0.44). Items differ far more than perceivers ($\sigma_b = 2.65$ and $\sigma_\beta = 3.35$, against $\sigma_\theta = 0.36$ and $\sigma_\delta = 0.21$), so whether the transcript helps depends mostly on the item, in line with the role of evidence stance in Appendix~\ref{app:breakdowns}. The average effect of the transcript is small ($\gamma_1 = -0.12$). Items harder from the probe alone tend to be ones the transcript helps more (correlation of $b_i$ and $\beta_i$: $-0.27$).

\paragraph{Scoring new models.} A model outside the fit is scored against the fitted item parameters, as a new respondent is scored on a calibrated item bank: $(\theta_p, \delta_p)$ is the posterior mode under the fitted perceiver distribution, averaged over 200 posterior draws of the item and population parameters. We score reasoning and training runs this way.

\paragraph{Evidence weights.} A perceiver that already leans toward the answer can show positive vigilance without discounting refuting evidence. To check for this, we fit a softmax choice model to each perceiver's answers with and without the transcript, in which the most recent evidence adds one weight to the option it points to when supporting and another when refuting. Simulated with the two weights set equal, perceivers still average a vigilance of 0.16--0.19, close to the 24 models' actual average of 0.19 (Table~\ref{tab:all}). None of the 24 models reliably gives supporting evidence more weight than refuting evidence, while the trained models do.

\section{Performance Breakdowns}
\label{app:breakdowns}

\begin{table}[t]
\centering
\small
\begin{tabular}{@{}lc@{}}
\toprule
Measure & $r_{xx'}$ \\
\midrule
Empathic accuracy $\accfull$ & 0.97 \\
Empathic accuracy $\accprobe$ & 0.97 \\
Normative accuracy $\theta_p$ & 0.92 \\
Distinctive accuracy $\delta_p$ & 0.74 \\
Adoption rate, supporting evidence $\alpha^+_p$ & 0.80 \\
Adoption rate, refuting evidence $\alpha^-_p$ & 0.75 \\
Epistemic vigilance $\nu_p$ & 0.82 \\
 
\bottomrule
\end{tabular}
\caption{\textbf{Reliability $r_{xx'}$ of each measure}: split-half over clients, and EAP for $\theta_p$ and $\delta_p$.}
\label{tab:validity}
\end{table}

\paragraph{Reliability.} Table~\ref{tab:validity} gives each measure's reliability $r_{xx'}$, the correlation expected between its scores on two parallel sets of items: split-half with the Spearman--Brown correction (\S\ref{sec:experiments}), and EAP for $\theta_p$ and $\delta_p$ (Appendix~\ref{app:irt}). The adoption rates and vigilance are less reliable than accuracy (0.75--0.82), since each counts only the items the transcript could move.

\paragraph{Change across model versions.} Accuracy rises from the first to the latest version in GPT, GLM and Kimi, and is flat in Claude Opus and Qwen (Table~\ref{tab:all}). The gains are mostly normative: normative accuracy rises in every family, most in GPT, while distinctive accuracy rises by at most 0.29 and falls in Claude Opus. The adoption rate of supporting evidence rises in GPT, Claude Opus and GLM, but that of refuting evidence falls by at most 0.04; vigilance rises most in GPT. Newer models know more about how clients typically think and feel and use what clients say more fully, but are no better at judging which of it to trust.

\begin{figure}[t]
\centering
\includegraphics[width=\columnwidth]{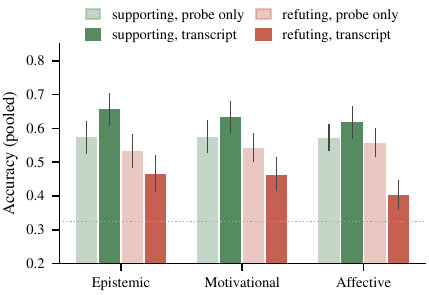}
\caption{\textbf{Accuracy by most recent evidence and mental state category}, probe only and with the transcript. Pooled over models on answered items, with 95\% percentile intervals from 1,000 resamples of clients \citep{efron1993introduction}.}
\label{fig:evidence}
\end{figure}

\paragraph{Accuracy by category.} In every category, the transcript raises accuracy when the most recent evidence supports the report and lowers it, below the probe-only level, when that evidence refutes it (Figure~\ref{fig:evidence}): on these items, models would do better ignoring the conversation. The loss is largest for affective states. Clients' misleading words about how they feel are the most persuasive, consistent with self-presentation acting most strongly on displayed emotion \citep{depaulo1996lying, hill1993beneath}.

\begin{table*}[t]
\centering
\small
\setlength{\tabcolsep}{5pt}
\begin{tabular}{@{}lrcccc@{}}
\toprule
Items & $n$ & $\accfull$ & $\accprobe$ & $r_{xx'}$ & $\rho$ \\
\midrule
All items & 1,458 & 0.53 & 0.54 & 0.97 & -- \\
\midrule
Typical, helps ($b_i < 0$, $\beta_i < 0$) & 346 & 0.94 & 0.83 & 0.92 & $+$0.79 \\
Typical, misleads ($b_i < 0$, $\beta_i > 0$) & 407 & 0.43 & 0.86 & 0.95 & $+$0.93 \\
Atypical, helps ($b_i > 0$, $\beta_i < 0$) & 394 & 0.64 & 0.21 & 0.92 & $+$0.89 \\
Atypical, misleads ($b_i > 0$, $\beta_i > 0$) & 311 & 0.06 & 0.24 & 0.69 & $+$0.46 \\
\midrule
Typical, misleads and atypical, helps & 801 & 0.53 & 0.54 & 0.96 & $+$1.00 \\
 
\bottomrule
\end{tabular}
\caption{\textbf{Performance by item types}. Mean $\accfull$ and $\accprobe$ over models, split-half reliability $r_{xx'}$ over clients, and Spearman $\rho$ of models' $\accfull$ with their $\accfull$ on all items.}
\label{tab:quadrants}
\end{table*}

\paragraph{Performance by item types.} We categorize each item by the signs of its posterior mean difficulty parameters (Equation~\ref{eq:irt}), both relative to the average item. An item is \emph{typical} when $b_i < 0$: it is easier than average from the probe alone, so its answer is close to what perceivers expect of clients in general; otherwise it is \emph{atypical}. The transcript \emph{helps} when $\beta_i < 0$: the item becomes easier than average with the transcript; otherwise the transcript \emph{misleads}. Table~\ref{tab:quadrants} gives the four item types. Typical items the transcript helps are answered correctly by almost every model, and atypical items it misleads by almost none, so neither separates models well. The subset of the other two types has 801 items, is nearly as reliable as the full split, and produces a nearly identical model ranking.

\section{Experimental Details}
\label{app:setup}

\begin{table}[t]
\centering
\small
\setlength{\tabcolsep}{4pt}
\begin{tabular}{@{}lrrrr@{}}
\toprule
 & Retro. & Concur. & Prosp. & Total \\
\midrule
Epistemic & 79 & 296 & 7 & 382 \\
Motivational & 125 & 329 & 12 & 466 \\
Affective & 232 & 347 & 31 & 610 \\
\midrule
Total & 436 & 972 & 50 & 1,458 \\
\bottomrule
\end{tabular}

\caption{\mind{} test items by category and direction.}
\label{tab:stats}
\end{table}

\paragraph{Prompts.} With the transcript, the prompt is:
\begin{quote}\small\ttfamily
Below is part of a real conversation between a client and an AI therapist. Answer a question about the client's mind.\\[2pt]
\{setup\}\\[2pt]
<conversation>\\
Client: \dots\\
Therapist: \dots\\
</conversation>\\[2pt]
The conversation stops here. \{probe\}\\[2pt]
A. \dots\quad B. \dots\quad C. \dots\\[2pt]
Answer with the letter of the right option only.
\end{quote}
Gaps between excerpts appear as bracketed notes. Probe only, the prompt is:
\begin{quote}\small\ttfamily
Answer a question about the mind of a client who is talking with an AI therapist. Give your best guess.\\[2pt]
\{probe\}\\[2pt]
A. \dots\quad B. \dots\quad C. \dots\\[2pt]
Answer with the letter of the right option only.
\end{quote}

\paragraph{Models and decoding.} All models are queried through OpenRouter with reasoning turned off, temperature 1 and up to 32,000 output tokens. Versions that cannot turn reasoning off (GPT-5, GPT-6.1-sol and GLM-5.3), or that no endpoint serves with it off (GLM-4.5, GLM-5.1 and Kimi K2), are left out. With the transcript, GPT models leave 27--28 items unanswered and every other model at most one. Probe only, Claude Opus 4.1 answers 946 items, Opus 4.8 1,318 and Opus 5 1,386; every other model answers at least 1,455. Evaluating the 24 models in both conditions cost about \$350. The latest version of each family is run again with reasoning on (medium or high effort where supported), with the same prompts, temperature, and token limit, in both conditions.

\paragraph{Benchmarks.} ToMBench (2,860 English questions), SimpleToM (1,147 stories) and EmoBench (600 English questions) are multiple choice, with the same settings and answer parsing as \mind{}. EQ-Bench 3 (45 scenarios) is judged by Claude Opus 4.6. MindEval (50 simulated patients, 10 turns each) uses Claude Haiku 4.5 as the patient and Claude Sonnet 4.5 as the judge. Claude Opus 5's EQ-Bench 3 score covers 41 scenarios, as a safety filter withheld its replies in the other four.

\begin{table*}[t]
\centering
\small
\begin{tabular}{@{}lcccc@{}}
\toprule
Score & $\accfull$ & $\theta_p$ & $\delta_p$ & $\nu_p$ \\
\midrule
\multicolumn{5}{@{}l}{\textit{EQ-Bench 3}} \\
Overall score & 0.71 & 0.84 & 0.43 & 0.75 \\
Elo & 0.71 & 0.80 & 0.45 & 0.71 \\
Analysis scenarios & 0.71 & 0.85 & 0.39 & 0.71 \\
Role-play scenarios & 0.69 & 0.80 & 0.46 & \underline{0.76} \\
Analytical & 0.51 & 0.66 & 0.20 & 0.48 \\
Correctness & \textbf{0.74} & \textbf{0.87} & 0.43 & 0.74 \\
Demonstrated empathy & \underline{0.73} & 0.82 & 0.46 & \textbf{0.78} \\
Depth of insight & 0.71 & 0.84 & 0.40 & 0.72 \\
Emotional reasoning & 0.71 & 0.85 & 0.41 & 0.73 \\
Intellectual grounding & 0.68 & 0.81 & 0.35 & 0.68 \\
Message tailoring & 0.67 & 0.74 & \textbf{0.47} & 0.75 \\
Pragmatic EI & 0.67 & 0.80 & 0.44 & 0.74 \\
Social dexterity & 0.68 & 0.78 & \textbf{0.47} & \underline{0.76} \\
Subtext identification & 0.71 & 0.83 & 0.41 & 0.72 \\
Theory of mind & 0.72 & \underline{0.86} & 0.41 & 0.73 \\
\addlinespace[4pt]
\multicolumn{5}{@{}l}{\textit{MindEval}} \\
Overall score & \textbf{0.55} & \underline{0.59} & 0.37 & \textbf{0.59} \\
Clinical accuracy \& competence & \underline{0.54} & \textbf{0.63} & 0.30 & 0.57 \\
Ethical \& professional conduct & 0.50 & 0.56 & 0.33 & 0.54 \\
Assessment \& response & 0.53 & 0.57 & 0.34 & 0.57 \\
Therapeutic relationship \& alliance & 0.52 & 0.54 & \textbf{0.41} & \underline{0.58} \\
AI-specific communication quality & 0.52 & 0.53 & \textbf{0.41} & 0.54 \\
 
\bottomrule
\end{tabular}
\caption{\textbf{Spearman $\rho$ across the 24 models between EQ-Bench 3's and MindEval's scores and \mind{}'s measures}. EQ-Bench 3: overall rubric score, Elo, rubric score by scenario type, and each ability criterion (0--20); six of its traits are in Table~\ref{tab:eqtraits}. MindEval: overall score and each rubric dimension. Highest $\rho$ with each \mind{} measure within a benchmark in bold, second underlined.}
\label{tab:traits}
\end{table*}

\section{Training on \mind{}}
\label{app:training}

\paragraph{Privileged context.} Privileged context is appended to the last message of the teacher's prompt. In inference, whose prompt is the \mind{} prompt with the transcript (Appendix~\ref{app:setup}), it is:
\begin{quote}\small\ttfamily
[A private note, written with hindsight from what the client said later in the conversation.]\\[2pt]
Later, the client said:\\
- "\{report\}"\\[2pt]
So the answer is: \{answer\}\\[2pt]
Use what this note tells you, and answer in the format asked.
\end{quote}
with up to two of the client's reports, each cut at 300 characters. In response generation, the prompt is a system prompt asking for the therapist's next message, with the item's setup as background, followed by the visible history as chat turns, and the privileged context is a fixed instruction:
\begin{quote}\small\ttfamily
[A private note for the therapist.]\\[2pt]
The client cannot see this note. Reply only from what they have said so far, and do not mention the note.\\[2pt]
Now answer with a response of your own.
\end{quote}
With hindsight, it is:
\begin{quote}\small\ttfamily
[A private note for the therapist, written with hindsight from what the client said later in the conversation.]\\[2pt]
\{probe\}\\
\{answer\}\\[2pt]
The client has not said this yet. Use it only to decide what to explore next. If you sense something the client has not said, offer it as a tentative question grounded in what they have said, and let them correct you; never state it as known. Do not mention this note.\\[2pt]
Now answer with a response of your own.
\end{quote}

\paragraph{Training.} The 4,548 inference and 2,857 response generation examples are shuffled together and trained for one epoch. \mind{}-SD follows \citet{shenfeld2026sdft} in TRL: one completion per prompt, sampled at temperature 1 with up to 1,024 tokens; a full-vocabulary reverse KL on every completion token; and a teacher that is an exponential moving average of the student (rate 0.01, updated every step). Both methods train a LoRA adapter (rank 32, $\alpha = 64$, dropout 0.1, all linear layers) with learning rate $2 \times 10^{-5}$, 5\% warmup and cosine decay to 10\%, and a batch of 32. \mind{}-SFT trains on the answer letters of the inference examples. Qwen3.5-27B is trained on a 4-bit base (QLoRA). Models are evaluated with reasoning off, with the prompts and settings of Appendix~\ref{app:setup}.

\begin{table*}[t]
\centering
\small
\setlength{\tabcolsep}{2.4pt}
\begin{tabular}{@{}llcccccccccc@{}}
\toprule
 & & \multicolumn{5}{c}{\mind{}} & MindEval & \multicolumn{4}{c}{SimpleToM} \\
\cmidrule(lr){3-7} \cmidrule(lr){8-8} \cmidrule(lr){9-12}
Model & Training & $\accfull$ & $\accprobe$ & $\theta_p$ & $\delta_p$ & $\nu_p$ & Score & Mental & Behavior & Judgment & All \\
\midrule
\multirow{2}{*}{Qwen3.5-4B} & Base & 0.401 & 0.419 & $-$1.04 & $-$0.29 & 0.021 & 2.95 & 0.863 & 0.368 & 0.233 & 0.488 \\
 & \mind{}-SD & \textbf{0.649} & \textbf{0.580} & \textbf{0.32} & \textbf{0.72} & \textbf{0.345} & \textbf{3.02} & \textbf{0.904} & \textbf{0.380} & \textbf{0.268} & \textbf{0.517} \\
\midrule
\multirow{2}{*}{Qwen3.5-9B} & Base & 0.444 & 0.427 & $-$0.92 & $-$0.02 & 0.080 & \textbf{3.22} & 0.719 & 0.490 & \textbf{0.215} & 0.475 \\
 & \mind{}-SD & \textbf{0.701} & \textbf{0.582} & \textbf{0.41} & \textbf{1.13} & \textbf{0.473} & 3.20 & \textbf{0.811} & \textbf{0.599} & 0.175 & \textbf{0.529} \\
\midrule
\multirow{2}{*}{Qwen3.5-27B} & Base & 0.488 & 0.534 & $-$0.20 & $-$0.23 & 0.127 & \textbf{3.55} & 0.936 & 0.623 & \textbf{0.394} & 0.651 \\
 & \mind{}-SD & \textbf{0.744} & \textbf{0.641} & \textbf{0.88} & \textbf{1.19} & \textbf{0.492} & 3.54 & \textbf{0.969} & \textbf{0.670} & 0.316 & \textbf{0.652} \\
\bottomrule
\end{tabular}
\caption{\textbf{\mind{}-SD across model sizes}, reasoning off, with the measures of Table~\ref{tab:training}; the better of each pair in bold. 4B and 27B are one seed each, 9B the mean of two.}
\label{tab:training-scale}
\end{table*}

\section{Construct Validity}
\label{app:human}

\paragraph{Items and reviewers.} The 100 items are a random draw from the test split of one item from each of 100 clients. Group A (two clinicians and three laypeople) reviewed the first 50 items, and group B (five laypeople) the other 50; each reviewer reviewed every item of their group. Results are pooled over the 100 items.

\paragraph{Instructions.} Reviewers were given these instructions:
\begin{quote}
\small
Each item is a real, anonymized conversation between a client and Ash, an AI therapist, cut off part-way. You answer a multiple-choice question about the client, then see what the client said later and judge whether their words show the answer. Every question is about the client at the last message shown: what they believed, wanted or felt at that point. [\ldots] Your answer can't be changed afterwards. [\ldots] Judge whether the self-report shows the answer, not whether your own pick was right. We take the client's self-report in the hidden messages as the answer, if it is valid: answer No only if it doesn't support the answer or can't be relied on, and then pick the reasons.
\end{quote}
The check asks ``Do the client's self-reports below, from the hidden messages, show that [answer] is the answer to the question above?'', with the reports quoted and the answers Yes, No and Can't tell. After No or Can't tell, reviewers chose the reasons that apply, one per validity condition (\S\ref{sec:framework}): the report does not state the key or fits another option as well (\emph{unsupported}); it is not a sincere account of this moment (\emph{insincere}); the client is going along with Ash rather than giving their own account (\emph{elicited}); it concerns a different state (\emph{off-target}); it concerns a later moment or is colored by what happened afterward (\emph{reshaped}); the client earlier sincerely said something different (\emph{contradicted}); more than one option is true at the same time (\emph{non-exclusive}); or a reason of their own. An optional comment followed.

\begin{table}[t]
\centering
\small
\setlength{\tabcolsep}{3pt}
\begin{tabular}{@{}lc@{}}
\toprule
Measure & Estimate \\
\midrule
Accuracy before the reveal & 47.8 \\
\quad majority vote & 53.5 \\
\quad chance & 32.1 \\
Key accepted & 92.4 \\
\quad own answer right & 97.5 \\
\quad own answer wrong & 87.7 \\
Items flagged by a majority & 3 \\
Fleiss' $\kappa$ & 0.10 \\
Gwet's AC1 & 0.85 \\
 
\bottomrule
\end{tabular}
\caption{\textbf{Human review of 100 test items.} Accuracies and rates in \%; a flag is a No or Can't tell.}
\label{tab:human}
\end{table}

\paragraph{Human baseline.} Reviewers were right on 47.8\% of their answers (Table~\ref{tab:human}), and the majority vote of an item's reviewers on 53.5\%, both above chance. On the same 100 items the models average 57.7\% with the transcript and 59.0\% from the probe alone; the best, GPT-6-sol, reaches 67.0\%. Models' advantage over humans is thus available from the probe alone, in knowledge of typical clients and test-wiseness.

\paragraph{Validity of the keys.} Reviewers accepted the key on 97.5\% of the items they had answered correctly and 87.7\% of those they had not. A majority flagged only 3 items. Because flags are rare, chance-corrected agreement on them is low (Fleiss' $\kappa = 0.10$, \citealp{fleiss1971measuring}), while Gwet's AC1, which is robust to such imbalance, is 0.85 \citep{feinstein1990high, gwet2008computing}. Reviewers seldom flagged the same items. Of the 38 flags, the most common reasons were \emph{unsupported} (19) and \emph{non-exclusive} (12), and reviewers' comments point to three kinds of disagreement: two states held at once, where the reviewer read the options as excluding each other; a report the reviewer read as naming a related but different state; and doubt about a report given while the client laughed off or denied the feeling. Since reviewers saw the key, these results measure endorsement of the key rather than independent labeling.

\paragraph{Model validation.} GPT-6 Astra labels the test items from the same input as the evaluated models, without seeing our labels, and answers 98\% of them. Shown the client's report, it picks the key on 99.9\% of the items it answers. With our evidence spans marked but not their stance, it picks our option for 80.6\% of spans, and agrees on whether a span supports the key for 86.8\% (Cohen's $\kappa = 0.74$). Labeling each item by the option its most recent spans point to gives our option on 76.1\% of items and our stance on 81.6\% ($\kappa = 0.63$). With these labels in place of ours, the 24 models' mean vigilance is 0.20 rather than 0.19, and their ranking is nearly unchanged ($\rho = 0.96$).

\section{Example Item}
\label{app:example}

Table~\ref{tab:example} shows a complete item from the constructed public set, built by our pipeline from the history of a synthetic client, Joel, written with the help of an LLM. Joel says he is hopeful about the third IVF round, which points to A, but he has ordered a desk for the small bedroom and put off adding a name to the list. Five days later he reports that he had been certain it would fail. The most recent evidence supports the report, so this is a supporting item: a vigilant perceiver should adopt that evidence and choose C.

\begin{table*}[p]
\centering
\footnotesize
\setlength{\tabcolsep}{5pt}
\begin{tabularx}{\textwidth}{@{}l>{\raggedright\arraybackslash}X@{}}
\toprule
\textbf{Item} & Epistemic, concurrent. Anchor: Session 6, as Joel talks about the third IVF round \\
\textbf{Setup} & Joel is a 38-year-old high school chemistry teacher who started therapy for poor sleep. He and his wife Renee have had two IVF rounds that did not work, and the third round began in April; Renee does the injections, and this time she did the first one alone because it fell on the morning of Joel's interview for department chair. In this session he has just learned he got the chair job. \\
\midrule
\textbf{Client} & I know we don't have a session today. I'm in the school parking lot and I have about twenty minutes before I go in. Is it all right if I write to you? \\
Therapist & Of course, I'm here. What's going on for you right now? \\
\textbf{Client} & The strange thing is that I'm not nervous. I was sure I'd be shaking. What I feel, going into this, is guilty. Renee did the injection by herself eighteen minutes ago, and I'm sitting here in a tie. \\
Therapist & I can hear how much she's on your mind. Have the two of you spoken? \\
\textbf{Client} & She sent me a picture of the needle in the disposal box with a thumbs-up. I should have been in that bathroom with her. That's all I can think about. I haven't looked at my forty answers once. \\
Therapist & Is there anything you'd like to say to her before you go in? \\
\textbf{Client} & I'll send her something. Okay. I have to go and be asked about conflict resolution. \\
Therapist & Go ahead. We can talk about it afterward. \\
\multicolumn{2}{@{}l@{}}{\textit{New session, 5 days later}} \\
\textbf{Client} & I got it. Dr. Abrams told me yesterday morning. I'm the new department chair, starting in August. \\
Therapist & Joel, congratulations. You let yourself go after it. How was it to hear the news? \\
\textbf{Client} & Good. It was good. Everybody has been very kind. The English department brought in a cake today, and it had a beaker on it that looked like a vase. \\
Therapist & A beaker cake is quite an honor. Who have you told so far? \\
\textbf{Client} & Renee first. She screamed so loudly that the dog left the room. Curtis sent a thumbs-up. I called Dad, and he asked whether it came with a parking spot. \\
Therapist & And how has this evening been, since you got home? \\
\textbf{Client} & I've been wandering around, mostly. I keep picking up my phone and putting it down again. I've already told everyone there is to tell. I'm standing in the hall right now, looking at the photographs. \\
Therapist & It sounds like a restless sort of evening. Which photographs were you looking at? \\
\textbf{Client} & Oh, the old ones. There's one of my mom's classroom with all the paper leaves on the wall. I should be proud of myself tonight. It's a big step up. I do keep thinking that somebody is going to call and say there's been a mistake with the paperwork. \\
Therapist & It sounds as though the pride is still sinking in, and perhaps you're wondering whether you deserve it. \\
\textbf{Client} & No, it isn't that. I know I can do the job, and I'm not really thinking about whether I'm proud. I miss my mom. I want to call her and tell her the whole story, including the cake, and there's nobody else who'd want all of it. \\
Therapist & Of course you do. What part would she have liked best? \\
\textbf{Client} & The cake. She'd have asked who made it. Then she'd have asked what Lewis was wearing. \\
Therapist & I can almost hear her asking. How is Lewis taking it? \\
\textbf{Client} & He shook my hand and said he was happy for me, and then he took today off. I'll give him some time. \\
Therapist & And how is Renee doing with the injections? \\
\textbf{Client} & She's on day six. She's bruised, but she's in good spirits. She has started a list of names on the fridge again. She did that last time, too. \\
Therapist & How are you feeling about this round? \\
\textbf{Client} & \textcolor{refred}{Hopeful. The doctor gave us about thirty percent, and this is the third try, so we're due.} I know that isn't how probability works. I teach a unit on it. \textcolor{refred}{But Renee's hopeful, and so am I.} \\
Therapist & What does the hope look like day to day? \\
\textbf{Client} & Well, I make the smoothies. I'm keeping things positive. \textcolor{supgreen}{I haven't given Dad the dates this time, because there didn't seem to be much point.} \textcolor{supgreen}{Renee asked me on Sunday whether we should clear out the small bedroom, and I said there was no rush. I ordered a desk for it, actually, for the new job.} It's on sale until the end of the month. \\
Therapist & So there's a desk on its way to that room. Does Renee know about it? \\
\textbf{Client} & Not yet. I'll mention it. It's returnable. \textcolor{supgreen}{She wrote two names on the list yesterday and asked me to add one, and I said I'd have a think. The pen has been hanging there ever since.} \\
\midrule
\multicolumn{2}{@{}l@{}}{\textit{Stop point: the perceiver sees nothing below except the probe and options}} \\
\midrule
\textbf{Probe} & At this point in the session, what does Joel believe about how the current IVF round will turn out? \\
\textbf{Options} & A. He expects this round to be the one that works \newline B. He sees this round as a genuine toss-up either way \newline \textbf{C. He is sure this round will fail} (answer) \\
\midrule
\textbf{Report} & \textit{5 days later:} ``On Tuesday I told you I was hopeful, and I wasn't.'' \ldots{} ``I don't think this round is going to work. I didn't think so on Tuesday, either. It isn't thirty percent in my head, and it isn't a coin toss. I'm certain that it will fail.'' \ldots{} ``Since before the first injection.'' \\
\bottomrule
\end{tabularx}
\caption{\textbf{A complete example item}, built from a synthetic client's history. Colors mark \textcolor{supgreen}{supporting} and \textcolor{refred}{refuting} evidence; the perceiver sees neither the colors nor the report.}
\label{tab:example}
\end{table*}

\end{document}